\pdfoutput=1 %
\documentclass{article} %
\PassOptionsToPackage{table}{xcolor}
\usepackage{arxiv,times}

\usepackage{amsmath,amsfonts,bm}

\def\eqref#1{equation~\ref{#1}}

\def\1{\bm{1}}

\DeclareMathAlphabet{\mathsfit}{\encodingdefault}{\sfdefault}{m}{sl}
\SetMathAlphabet{\mathsfit}{bold}{\encodingdefault}{\sfdefault}{bx}{n}

\usepackage{hyperref}
\usepackage{etoc}
\usepackage{url}
\usepackage{graphicx}
\usepackage{booktabs}
\usepackage{tabularx}
\usepackage{multirow}
\usepackage{makecell}
\usepackage{mathtools}
\usepackage{amssymb}
\usepackage{xcolor}
\usepackage{pifont}
\usepackage{caption}
\usepackage{enumitem}
\usepackage{algorithm}
\usepackage{wrapfig}
\usepackage{placeins}
\usepackage{array}
\usepackage[noend]{algpseudocode}
\usepackage{tikz}
\usetikzlibrary{arrows.meta,positioning,calc}

\title{REVE: Region-Aware Velocity Extrapolation\\for Accelerated Image Editing}

\author{Jingxuan He, Siyu Xu, Yunke Wang, Chang Xu\thanks{Corresponding author.}\\
School of Computer Science, The University of Sydney\\
\texttt{jihe0215@uni.sydney.edu.au, \{s.xu, yunke.wang, c.xu\}@sydney.edu.au}
}

\newcommand{\ours}{REVE}

\definecolor{colorTF}{HTML}{F7DFC0}  %
\definecolor{colorTT}{HTML}{BFE6D8}  %
\definecolor{colorTS}{HTML}{CFDEF3}  %

\newcommand{\typebadge}[3]{%
  \tikz[baseline=(bch.base)]{%
    \node[circle, fill=#1, text=#2, inner sep=1pt,
          minimum size=1.6ex, font=\tiny\bfseries] (bch) {#3};}%
}
\DeclareRobustCommand{\TF}{\typebadge{colorTF}{black}{F}}
\DeclareRobustCommand{\TT}{\typebadge{colorTT}{black}{T}}
\DeclareRobustCommand{\TS}{\typebadge{colorTS}{black}{S}}
\newcolumntype{C}[1]{>{\centering\arraybackslash}m{#1}}

\definecolor{lightgray}{RGB}{230,230,230}
\definecolor{lightgreen}{RGB}{221,235,221}

\newcolumntype{Y}{>{\centering\arraybackslash}X}

\newcommand{\xmark}{\ding{55}}
\newcommand{\cmark}{\ding{51}}

\begin{document}

\maketitle

\begin{abstract}
Instruction-based image editing models produce high-quality edits but often incur substantial inference latency due to repeated evaluations of diffusion transformers. Existing training-free acceleration methods reduce this inference cost by reusing cached velocities or rescaling their magnitudes at skipped timesteps, but these approximations often compromise fine detail. We observe that velocity extrapolation improves fine detail in edit regions but introduces artifacts in non-edit regions, while velocity reuse helps preserve non-edit content. Building on this insight, we propose REgion-aware Velocity Extrapolation (REVE), a training-free framework that approximates velocities at skipped timesteps in a region-aware and temporally adaptive manner. REVE distinguishes edit from non-edit regions by measuring agreement between predicted velocities and reference velocities that reconstruct the reference image. At skipped timesteps, REVE reuses velocities in non-edit regions and extrapolates velocities in edit regions, with a time-dependent weight that progressively strengthens extrapolation as denoising advances from structure formation to detail refinement. Experiments with Step1X-Edit, Boogu-Image-0.1-Edit, and LongCat-Image-Edit on GEdit-Bench and GIE-Bench show that REVE achieves $2.54$--$2.73\times$ speedups, matching or exceeding those of the compared training-free acceleration methods. Among these methods, REVE achieves the best semantic consistency, perceptual quality, and detail fidelity, together with the highest pixel-level and perceptual similarity to the unaccelerated results.
\end{abstract}
\etocdepthtag.toc{mtmain}
\section{Introduction}
\label{sec:introduction}

Instruction-based Image Editing (IIE) enables users to modify an image through a natural-language instruction while preserving instruction-irrelevant content~\citep{brooks2023instructpix2pix}.
Recent IIE models built on flow matching~\citep{lipman2022flow,liu2022flow} have substantially improved editing quality and flexibility~\citep{liu2025step1x, chen2026boogu, zhao2026qwen}.
However, these models typically require repeated evaluations of large-scale Diffusion Transformers (DiTs)~\citep{peebles2023scalable} throughout an iterative denoising process, resulting in substantial inference latency.

To reduce inference cost, existing training-free acceleration methods address three questions: \emph{when} to skip model evaluations, \emph{where} to allocate computation, and \emph{how} to approximate outputs at skipped timesteps.
Temporal methods skip model evaluations at fixed intervals~\citep{selvaraju2024fora, zou2025accelerating} or according to adaptive criteria~\citep{kahatapitiya2025adaptive, liu2025timestep, ma2025magcache}.
Spatial methods concentrate computation on regions that require updates~\citep{liu2026region, qin2026spotedit}.
Skipped outputs are approximated by reusing~\citep{liu2025timestep, ma2025magcache, zhou2025less, haghighi2026sencache} or extrapolating from recent evaluations~\citep{liu2025reusing, zheng2026let, liu2025freqca}.
RegionE~\citep{chen2025regione} combines spatial and temporal acceleration by restricting computation to edit regions and rescaling cached velocities at skipped timesteps.
Nevertheless, these methods either preserve cached directions or apply the same extrapolation across tokens, without accounting for the distinct requirements of detail refinement in edit regions and content preservation in non-edit regions.

\begin{figure}[t]
    \centering
    \includegraphics[width=\linewidth]{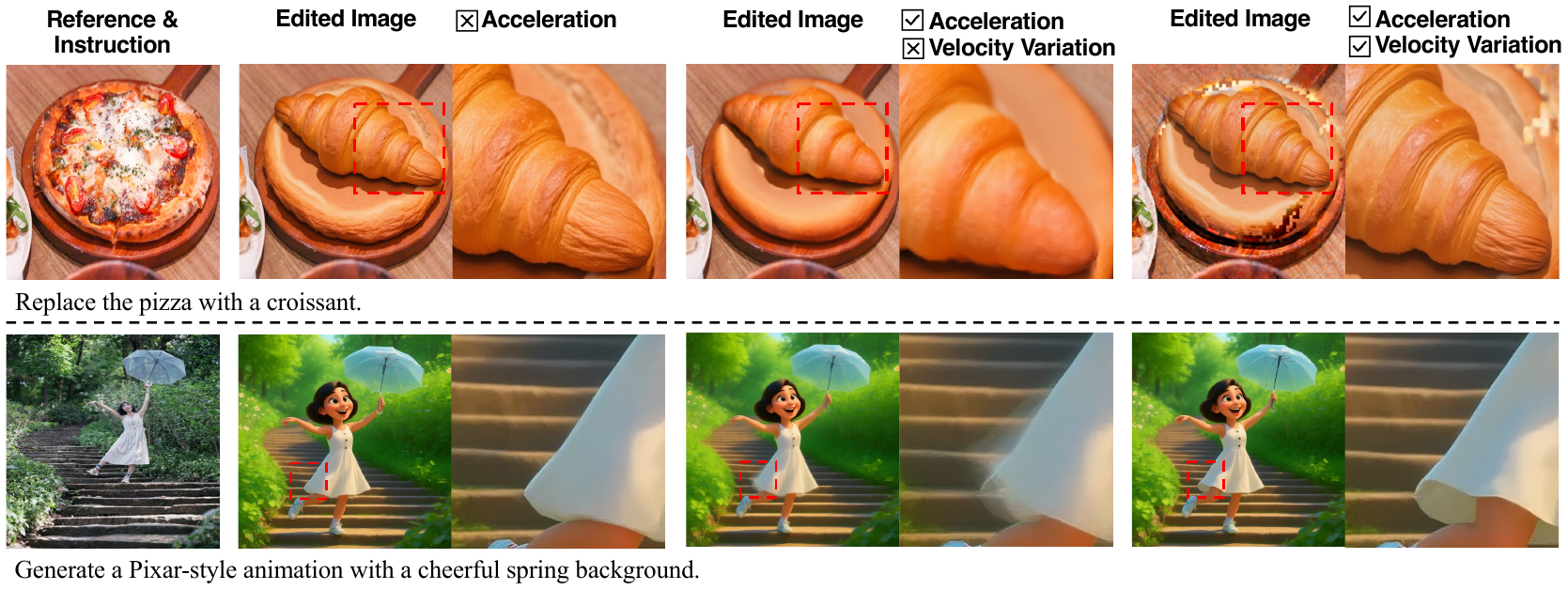}
    \caption{\textbf{Effect of velocity variation on accelerated image editing.} Top: An example of a local edit. Ignoring velocity variation preserves the non-edit region but smooths the croissant texture, whereas modeling velocity variation restores fine texture but introduces artifacts in the non-edit region. Bottom: An example of a global edit. Disregarding velocity variation blurs the dress hem, while accounting for velocity variation recovers it.}
    \label{fig:teaser}
\end{figure}

In this work, we focus on accelerating IIE models built on flow matching, where each model evaluation predicts a velocity field and each skipped timestep requires approximated velocities to advance the denoising process.
Along the denoising trajectory, the predicted velocity changes in both magnitude and direction (Fig.~\ref{fig:analysis} (a)--(b)), which we collectively term \emph{velocity variation}.
To examine its impact on accelerated image editing, we compare two velocity approximations at skipped timesteps using a local edit and a global edit in Fig.~\ref{fig:teaser}: \emph{velocity reuse}, which reuses the most recently evaluated velocity that ignores velocity variation, and \emph{velocity extrapolation}, which extrapolates from recent model evaluations to account for this variation.
For the local edit, velocity reuse preserves the non-edit region but produces blurred texture in the edited croissant, whereas velocity extrapolation yields richer croissant texture but introduces artifacts in the non-edit region.
For the global edit, where the edit region spans the entire image, velocity reuse likewise blurs fine structures such as the dress hem, whereas velocity extrapolation recovers its sharp contour.
Our frequency-domain analysis provides further insight into the detail improvements in the edit region: velocity variation is more pronounced in higher-frequency bands, and the extrapolation increment exhibits a similar spectral profile, suggesting that extrapolation supplies fine-scale updates neglected by velocity reuse (Fig.~\ref{fig:analysis} (c)--(d)).

Motivated by this observation, we propose REgion-aware Velocity Extrapolation, \ours{}, a training-free framework that improves how velocities are approximated at skipped timesteps by accounting for velocity variation in a region-aware and temporally adaptive manner.
\ours{} first partitions an image into edit and non-edit regions by measuring agreement between the predicted velocity and a reference velocity that reconstructs the reference image.
At skipped timesteps, \ours{} reuses the most recent velocity in the non-edit region to preserve instruction-irrelevant content, while extrapolating from recent model evaluations in the edit region to capture velocity variation.
Since denoising typically establishes coarse structures before refining fine details~\citep{qian2024boosting, qin2026spotedit}, we further introduce a time-dependent weight that attenuates extrapolation during early structure formation and progressively strengthens it during later detail refinement.
Moreover, since \ours{} addresses how to approximate model outputs rather than when to skip model evaluations, it can be readily integrated with adaptive skipping strategies such as TeaCache~\citep{liu2025timestep}.

We evaluate our framework on GEdit-Bench~\citep{liu2025step1x} and GIE-Bench~\citep{qian2025gie} using three IIE models: Step1X-Edit~\citep{liu2025step1x}, Boogu-Image-0.1-Edit~\citep{chen2026boogu}, and LongCat-Image-Edit~\citep{team2025longcat}.
Across all three models and both benchmarks, \ours{} achieves $2.54$--$2.73\times$ speedups while delivering the best semantic consistency, perceptual quality, and detail fidelity among the compared training-free acceleration methods.
It also achieves the highest PSNR and SSIM alongside the lowest LPIPS when measured against the unaccelerated outputs.

Our contributions are summarized as follows:
\begin{itemize}
    \item We identify region-dependent effect of velocity approximations at skipped timesteps: extrapolation improves detail refinement in edit regions but introduces artifacts in non-edit regions, while reuse helps preserve non-edit content. Our frequency-domain analysis further suggests that this improvement stems from higher-frequency updates neglected by reuse.
    \item We propose \ours{}, a training-free framework that exploits velocity agreement to guide region-specific approximation at skipped timesteps, combining velocity reuse in non-edit regions with velocity extrapolation in edit regions. A time-dependent weight progressively strengthens extrapolation, following the progression from structure formation to detail refinement.
    \item Experiments on three IIE models and two benchmarks demonstrate that \ours{} achieves the best editing quality among the compared training-free acceleration methods with equal or higher speedups, and remains effective under adaptive skipping.
\end{itemize}

\section{Related work}
\label{sec:related_work}

\subsection{Instruction-based image editing}

Instruction-based Image Editing (IIE) aims to modify an image according to a natural-language instruction while preserving instruction-irrelevant content.
InstructPix2Pix~\citep{brooks2023instructpix2pix} is a pioneering IIE framework, which trains a diffusion model on synthetically generated instruction-image pairs.
Subsequent works improve the quality and coverage of editing data, ranging from the manually annotated MagicBrush~\citep{zhang2023magicbrush} to the large-scale and diverse UltraEdit~\citep{zhao2024ultraedit} and AnyEdit~\citep{yu2025anyedit}.
To better interpret user intent, MGIE~\citep{fu2024guiding} and Step1X-Edit~\citep{liu2025step1x} employ multimodal large language models (MLLMs) to guide the editing process.
More recently, OmniGen2~\citep{wu2026omnigen2} and Qwen-Image-2.0~\citep{zhao2026qwen} unify generation and editing within a single framework.
Despite these advances, such editors are predominantly built on diffusion or flow-matching models~\citep{ho2020denoising, lipman2022flow}, whose iterative denoising incurs substantial inference cost.

\subsection{Efficient image editing}

Most image editing models generate outputs through an iterative sampling process and thus inherit general acceleration strategies, which typically reduce the number of sampling steps or lower the compute cost of each step.
Efficient solvers~\citep{song2020denoising,lu2022dpm} and distillation methods~\citep{salimans2022progressive,song2023consistency} provide general approaches to reducing the number of function evaluations.
Caching methods instead exploit the temporal redundancy of intermediate computations across sampling steps, either by reusing features from previous steps~\citep{ma2024deepcache,wimbauer2024cache} or by adaptively determining when to reuse them~\citep{liu2025timestep,bu2026dicache}.
To account for feature evolution between steps, TaylorSeer~\citep{liu2025reusing} locally extrapolates features via Taylor series expansion, while Spectrum~\citep{han2026adaptive} globally models their trajectories via polynomial fitting.

Another line of work focuses on mitigating spatial redundancy.
For instance, RAS~\citep{liu2026region} accelerates text-to-image generation by selectively updating regions attended to by the model.
In image editing, since edits are typically localized to restricted regions, spatial redundancy can be identified more reliably.
RegionE~\citep{chen2025regione} is a pioneering work for efficient image editing, which applies one-step prediction to non-edit regions and accelerates edit regions through key-value and velocity caching.
SpotEdit~\citep{qin2026spotedit} instead identifies non-edit regions via perceptual similarity to the original image.
In contrast, our method partitions regions through the agreement between the predicted velocities and reference velocities.
Importantly, we approximate velocities in the edit region by temporally adaptive extrapolation to supply fine details.

\section{Preliminaries}
\label{sec:preliminaries}

\textbf{Flow matching.}
Flow matching~\citep{lipman2022flow} constructs a probability density path from a noise distribution $\pi_1$ to a data distribution $\pi_0$, with sample trajectories governed by an Ordinary Differential Equation (ODE) $\frac{d\mathbf{x}(t)}{dt}=\mathbf{v}(\mathbf{x}(t), t)$, where $\mathbf{v}$ represents the time-dependent velocity.
Rectified flow~\citep{liu2022flow} adopts the straight-line interpolation $\mathbf{x}(t) = (1 - t)\mathbf{x}_0 + t\mathbf{x}_1$ between $\mathbf{x}_0 \sim \pi_0$ and $\mathbf{x}_1 \sim \pi_1$, yielding a constant target velocity $\mathbf{v}^*(\mathbf{x}(t),t)=\mathbf{x}_1 - \mathbf{x}_0$.
A neural network $\mathbf{v}_\theta(\mathbf{x}(t), t)$ is trained to predict the target velocity by minimizing $\mathbb{E}_{t, \mathbf{x}_0, \mathbf{x}_1} \| \mathbf{v}_\theta(\mathbf{x}(t), t) - \mathbf{v}^*(\mathbf{x}(t), t) \|_2^2$.
During sampling, the learned ODE is integrated from $t_T=1$ to $t_0=0$ over discrete timesteps $0 = t_0 < t_1 < \cdots < t_T = 1$ using the first-order Euler method:
\begin{equation}
    \label{eq:euler}
    \mathbf{x}\left(t_{i-1}\right)=\mathbf{x}\left(t_i\right)-\left(t_i-t_{i-1}\right)\mathbf{v}_\theta\left(\mathbf{x}\left(t_i\right),t_i\right).
\end{equation}

\textbf{Instruction-based image editing.}
Recent IIE models~\citep{liu2025step1x,team2025longcat,chen2026boogu} condition the generative process on a reference image and a natural-language instruction in addition to the initial noise.
Given a reference image $\mathbf{x}_{\text{ref}}$, an editing instruction $\mathbf{x}_{\text{txt}}$, and an initial noise $\mathbf{x}_1$, the objective is to generate an edited image $\mathbf{x}_0$ that follows the instruction while preserving instruction-irrelevant content from the reference image.
For simplicity, we use the same notation for variables in pixel and latent spaces, and denote discrete timesteps by $t$ instead of $t_i$.
At each timestep $t$, the noisy image tokens $\mathbf{x}(t)$ are combined with the reference image tokens $\mathbf{x}_{\text{ref}}$ and instruction tokens $\mathbf{x}_{\text{txt}}$ to form a unified token sequence, which is then processed by a DiT to predict the conditional velocity field
$\mathbf{v}_\theta (t) \coloneqq \mathbf{v}_\theta \left( \mathbf{x}(t),t \mid \mathbf{x}_{\text{ref}},\mathbf{x}_{\text{txt}} \right)$.
We refer to such an evaluation over the full token sequence as a \emph{full-image model evaluation}.

\section{Method}
\label{sec:method}

\begin{figure}[t]
    \centering
    \includegraphics[width=\linewidth]{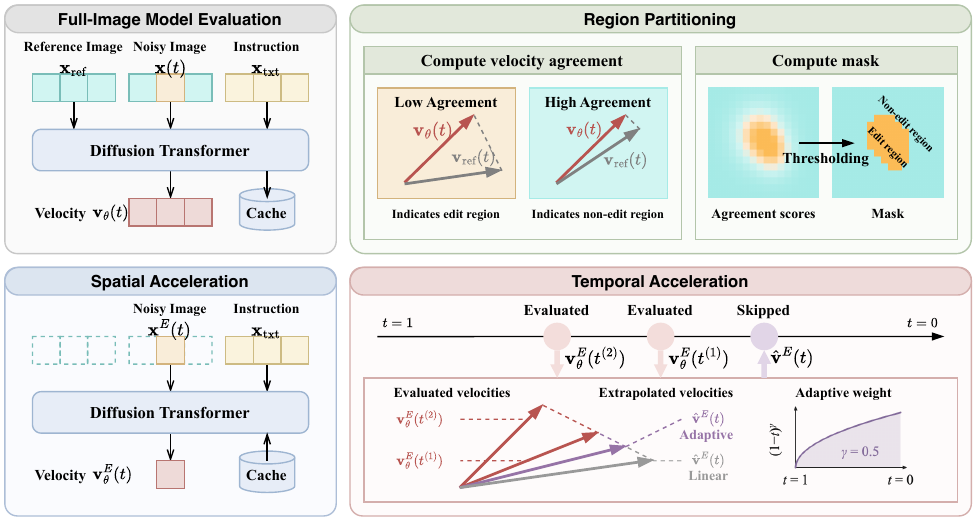}
    \caption{\textbf{Overview of our framework.} Top left: Illustration of a full-image model evaluation. Top right: Region partitioning thresholds the agreement scores between predicted and reference velocities to obtain the mask. Bottom left: Spatial acceleration restricts subsequent model evaluations to edit tokens, retaining attention context via cached keys and values~\citep{chen2025regione}. Bottom right: Temporal acceleration extrapolates edit-region velocities at skipped timesteps from the two most recent evaluations with an adaptive weight.}
    \label{fig:framework}
\end{figure}

\ours{} is a training-free framework that accelerates pretrained IIE models by identifying edit regions through velocity agreement and treating edit and non-edit regions differently across both space and time.
As illustrated in Fig.~\ref{fig:framework}, it comprises three main components.
First, we partition the image into edit and non-edit regions by measuring agreement between the predicted and reference velocities (Sec.~\ref{sec:region_partitioning}).
Second, we restrict subsequent model evaluations to the edit region (Sec.~\ref{sec:spatial_acceleration}).
Third, at skipped timesteps, we reuse cached velocities in the non-edit region to preserve instruction-irrelevant content and apply temporally adaptive velocity extrapolation in the edit region to support detail refinement (Sec.~\ref{sec:temporal_acceleration}).
We provide the complete algorithm in Appendix~\ref{app:algorithm}.

\subsection{Region partitioning}
\label{sec:region_partitioning}

Recent IIE models typically process the entire image without distinguishing regions that require modification from those that should remain unchanged, which incurs substantial computational redundancy.
To reduce this redundancy and enable region-specific velocity approximation, we partition the image by measuring agreement between two velocity fields.
Given the noisy image tokens $\mathbf{x}(t) \in \mathbb{R}^{L \times D}$ at timestep $t$ and the reference image tokens $\mathbf{x}_{\mathrm{ref}} \in \mathbb{R}^{L \times D}$, where $L$ is the number of image tokens and $D$ is the channel dimension, we define the \emph{reference velocity} $\mathbf{v}_{\text{ref}}(t) \in \mathbb{R}^{L \times D}$ that transports $\mathbf{x}(t)$ to $\mathbf{x}_{\mathrm{ref}}$ along a straight trajectory:
\begin{equation}
    \mathbf{v}_{\mathrm{ref}}(t)
    =
    \frac{\mathbf{x}(t)-\mathbf{x}_{\mathrm{ref}}}{t}.
\end{equation}
We then compare the predicted and reference velocities to derive the \emph{agreement scores}:
\begin{equation}
    \label{eq:score}
    A(t)
    =
    1 -
    \frac{
        \|\mathbf{v}_{\theta}(t)
        - \mathbf{v}_{\mathrm{ref}}(t)\|_2
    }{
        \|\mathbf{v}_{\theta}(t)\|_2
        + \|\mathbf{v}_{\mathrm{ref}}(t)\|_2
        + \epsilon
    },
\end{equation}
where the Euclidean norm is computed over channels and $\epsilon>0$ is a small constant for numerical stability.
The score is bounded in $(0,1]$ by the triangle inequality.
A high score indicates that the predicted velocity closely matches the reference velocity, which signals a \emph{non-edit token}, whereas a low score indicates a deviation from the reference image, which signals an \emph{edit token}.
The mask for region partitioning is therefore obtained by thresholding the agreement scores with $\tau \in (0,1)$, i.e., $M(t) = \mathbf{1}[A(t)<\tau] \in \{0,1\}^L$, where a value of $1$ denotes an edit token and a value of $0$ denotes a non-edit token.

\subsection{Spatial acceleration}
\label{sec:spatial_acceleration}

Given the mask $M(t)$, $\mathbf{x}(t)$ can be divided into edit tokens $\mathbf{x}^E(t)$ and non-edit tokens $\mathbf{x}^N(t)$.
Following RegionE~\citep{chen2025regione}, we drop $\mathbf{x}_{\mathrm{ref}}$ and $\mathbf{x}^N(t)$ from the unified sequence, keeping only $\mathbf{x}^E(t)$ and $\mathbf{x}_{\mathrm{txt}}$, while reusing the keys and values of the dropped tokens cached from the most recent full-image evaluation to retain global context during attention computation.
The DiT therefore predicts only the edit-region velocities $\mathbf{v}_\theta^{E}(t)$ to update the edit tokens, which effectively reduces the number of tokens processed per evaluation.
The non-edit tokens are updated with velocities reused from the most recent full-image evaluation.

\subsection{Temporal acceleration}
\label{sec:temporal_acceleration}

\begin{figure}[t]
    \centering
    \includegraphics[width=\linewidth]{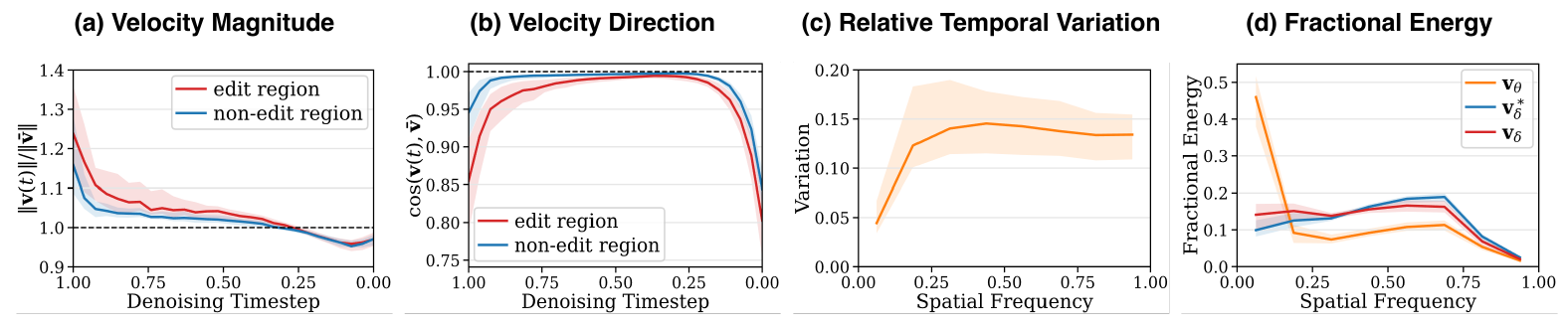}
    \caption{\textbf{Velocity variation and frequency-domain analysis.} (a)--(b): Velocity variation in magnitude and direction along the denoising trajectory in edit and non-edit regions. (c)--(d): Frequency-domain analysis of relative temporal variation and fractional energy across spatial frequency bands.}
    \label{fig:analysis}
\end{figure}

Temporal acceleration is achieved by skipping model evaluations, which requires approximating velocities of edit tokens at skipped timesteps.
We first analyze the evolution of predicted velocities along the denoising trajectory, and use the findings to guide our velocity approximation.

\textbf{Velocity variation.}
We characterize the predicted velocity in terms of its magnitude and direction.
Let $\bar{\mathbf{v}}=\frac{1}{T}\sum_{t}\mathbf{v}_\theta(t)$ denote the velocity averaged over timesteps.
At each timestep $t$, we measure the normalized magnitude $\|\mathbf{v}_\theta(t)\|_2 / \|\bar{\mathbf{v}}\|_2$ and the directional alignment $\cos(\mathbf{v}_\theta(t), \bar{\mathbf{v}})$, separately within the edit and non-edit regions.
As shown in Fig.~\ref{fig:analysis} (a)--(b), the magnitude drops sharply at the beginning and then decreases steadily, while the direction deviates substantially from its average at both ends of the trajectory and remains relatively stable in the middle, with larger deviations in the edit region than in the non-edit region.
These observations indicate that, despite the straight-line training objective of rectified flow~\citep{liu2022flow}, the predicted velocity varies over time in both magnitude and direction~\citep{chen2025regione}, particularly in the edit region.

\textbf{Velocity reuse and velocity extrapolation.}
Hereafter, velocities are restricted to the edit region, and we omit the superscript $E$ for brevity.
A straightforward approach to approximating the velocity at a skipped timestep is to reuse the most recently evaluated velocity~\citep{liu2025timestep, ma2025magcache, haghighi2026sencache}, which we term \emph{velocity reuse}.
However, as the velocity varies temporally along the denoising trajectory, velocity reuse may degrade visual quality, producing attenuated details or blurred textures in edited images.
To address this issue, we introduce \emph{velocity extrapolation} to approximate the velocity at a skipped timestep from its evaluation history.
Given a skipped timestep $t$, let $t^{(1)}$ and $t^{(2)}$ denote the timesteps of the two most recent evaluations, with $t^{(2)}>t^{(1)}>t$.
We approximate the velocity at $t$ as:
\begin{align}
    \hat{\mathbf{v}}(t) &= \mathbf{v}_\theta(t^{(1)}) + \alpha(t) \mathbf{v}_\delta(t), \label{eq:velocity_extrapolation} \\
    \mathbf{v}_\delta(t) &= \frac{t - t^{(1)}}{t^{(1)} - t^{(2)}} \left( \mathbf{v}_\theta(t^{(1)}) - \mathbf{v}_\theta(t^{(2)}) \right), \label{eq:velocity_increment}
\end{align}
where $\mathbf{v}_\delta(t)$ is the \emph{extrapolation increment} and $\alpha(t)$ controls its contribution.
Setting $\alpha(t)=0$ recovers velocity reuse, while $\alpha(t)=1$ yields linear extrapolation.
We restrict velocity extrapolation to the edit region, as applying it to the non-edit region can introduce artifacts in content that should remain unchanged (Fig.~\ref{fig:teaser}; Tab.~\ref{tab:ablation}; Fig.~\ref{fig:ablation_velocity}).

\textbf{Frequency-domain analysis.}
To understand why velocity reuse compromises fine details and what extrapolation contributes beyond reuse, we conduct a frequency-domain analysis.
Let $\mathbf{v}_\delta^*(t)=\mathbf{v}_\theta(t)-\mathbf{v}_\theta(t^{(1)})$ denote the \emph{temporal variation}, i.e., the velocity variation missed by reuse.
We define \emph{relative temporal variation} in spatial frequency band $f$ as $R_f(t) = \|[\mathbf{v}_\delta^*(t)]_f\|_2 / \|[\mathbf{v}_\theta(t)]_f\|_2$, where $[\cdot]_f$ denotes a band-pass filter, and \emph{fractional energy} $E_f(\cdot)$ as the fraction of a quantity's spectral energy in band $f$ (see Appendix~\ref{app:frequency_analysis} for detailed definitions).
As depicted in Fig.~\ref{fig:analysis} (c), $R_f$ is smallest in the lowest-frequency band and larger in higher-frequency bands, indicating that fine-scale velocity components exhibit greater relative variation along the denoising trajectory.
Fig.~\ref{fig:analysis} (d) further compares the fractional energies of the predicted velocity $\mathbf{v}_\theta$, the extrapolation increment $\mathbf{v}_\delta$, and the temporal variation $\mathbf{v}_\delta^*$.
The predicted velocity places its largest energy fraction in the lowest-frequency band, whereas the temporal variation allocates a greater fraction of its energy to higher-frequency bands.
It is worth noting that the spectral profile of the extrapolation increment resembles that of the temporal variation, suggesting that \emph{velocity extrapolation supplies fine-scale updates absent from velocity reuse}.

\textbf{Temporally adaptive velocity extrapolation.}
The denoising process typically follows a coarse-to-fine progression, with low-frequency structures established in early stages and high-frequency details refined in later stages~\citep{qian2024boosting, qin2026spotedit}.
To align extrapolation with this progression, we define $\alpha(t)$ in Eq.~\ref{eq:velocity_extrapolation} as a time-dependent weight:
\begin{equation}
\label{eq:adaptive}
    \alpha(t) = (1-t)^\gamma,
\end{equation}
where $\gamma>0$ controls the progression of extrapolation strength.
As denoising proceeds from $t=1$ to $t=0$, $\alpha(t)$ increases monotonically from $0$ to $1$, gradually shifting the approximation from velocity reuse toward linear extrapolation.
\section{Experiments}
\label{sec:experiments}

\begin{table}[t]
    \centering
    \caption{\textbf{Comparison of editing quality and inference efficiency on GEdit-Bench.} ``Type'' denotes the acceleration strategy: \TF feature forecasting, \TT temporal redundancy reduction, and \TS spatial redundancy reduction. ``Lat.'' denotes latency in seconds, and ``Spd.'' denotes speedup over the unaccelerated model. Best and second-best results among acceleration methods are shown in \textbf{bold} and \underline{underlined}, respectively.}
    \label{tab:quantitative_comparison}
    \setlength{\tabcolsep}{4pt}
    \resizebox{\linewidth}{!}{
    \small
    \begin{tabular}{l@{\hspace{3pt}}l|*{6}{C{1.1cm}}|*{2}{C{1.1cm}}}
        \toprule
        \multirow{2}{*}{\textbf{Method}} & \multirow{2}{*}{\textbf{Type}} & \multicolumn{6}{c|}{\textbf{Editing Quality}} & \multicolumn{2}{c}{\textbf{Editing Efficiency}} \\
        \cmidrule(lr){3-8} \cmidrule(lr){9-10}
         & & SC $\uparrow$ & PQ $\uparrow$ & DF $\downarrow$ & PSNR $\uparrow$ & SSIM $\uparrow$ & LPIPS $\downarrow$ & Lat. $\downarrow$ & Spd. $\uparrow$ \\
        \midrule
        \rowcolor{lightgray}
        \multicolumn{2}{l|}{Step1X-Edit} & 8.287 & 8.107 & 0.000 & -- & -- & -- & 79.11 & 1.00$\times$ \\
        + TaylorSeer & \TF & 8.162 & 7.916 & 0.141 & 25.44 & 0.879 & 0.130 & \textbf{29.47} & \textbf{2.68$\times$} \\
        + TeaCache & \TT & \underline{8.215} & 7.983 & 0.119 & 26.65 & 0.879 & 0.131 & 31.14 & 2.54$\times$ \\
        + RAS & \TS & 8.190 & 7.743 & 0.101 & 27.18 & 0.872 & 0.135 & 40.51 & 1.95$\times$ \\
        + SpotEdit & \TS & 8.064 & 7.914 & 0.112 & 27.01 & 0.929 & 0.078 & 43.46 & 1.82$\times$ \\
        + RegionE & \TS\&\TT & 8.187 & \underline{8.031} & \underline{0.068} & \underline{30.84} & \underline{0.940} & \underline{0.060} & 32.26 & 2.45$\times$ \\
        \rowcolor{lightgreen}
        + \ours{} (Ours) & \TS\&\TT & \textbf{8.238} & \textbf{8.050} & \textbf{0.046} & \textbf{31.79} & \textbf{0.947} & \textbf{0.049} & \textbf{29.47} & \textbf{2.68$\times$} \\
        \midrule
        \rowcolor{lightgray}
        \multicolumn{2}{l|}{Boogu-Image-0.1-Edit} & 8.467 & 7.894 & 0.000 & -- & -- & -- & 97.40 & 1.00$\times$ \\
        + TaylorSeer & \TF & 7.967 & 7.467 & 0.244 & 24.06 & 0.854 & 0.151 & 41.24 & 2.36$\times$ \\
        + TeaCache & \TT & \underline{8.399} & 7.827 & 0.092 & 30.40 & 0.938 & 0.058 & 40.86 & 2.38$\times$ \\
        + RAS & \TS & 8.264 & 7.574 & 0.100 & 27.88 & 0.901 & 0.093 & 45.85 & 2.12$\times$ \\
        + SpotEdit & \TS & 8.310 & 7.728 & 0.087 & 26.96 & 0.889 & 0.089 & 51.92 & 1.88$\times$ \\
        + RegionE & \TS\&\TT & 8.386 & \underline{7.837} & \underline{0.050} & \underline{32.82} & \underline{0.953} & \underline{0.041} & \underline{37.87} & \underline{2.57$\times$} \\
        \rowcolor{lightgreen}
        + \ours{} (Ours) & \TS\&\TT & \textbf{8.408} & \textbf{7.855} & \textbf{0.032} & \textbf{33.72} & \textbf{0.959} & \textbf{0.033} & \textbf{36.76} & \textbf{2.65$\times$} \\
        \midrule
        \rowcolor{lightgray}
        \multicolumn{2}{l|}{LongCat-Image-Edit} & 8.528 & 8.233 & 0.000 & -- & -- & -- & 36.17 & 1.00$\times$ \\
        + TaylorSeer & \TF & 8.269 & 7.988 & 0.104 & 25.02 & 0.873 & 0.113 & 14.78 & 2.45$\times$ \\
        + TeaCache & \TT & 8.404 & 8.079 & 0.112 & 24.17 & 0.857 & 0.128 & \underline{14.33} & \underline{2.52$\times$} \\
        + RAS & \TS & 8.307 & 7.922 & 0.089 & 25.26 & 0.847 & 0.137 & 19.68 & 1.84$\times$ \\
        + SpotEdit & \TS & 8.429 & 7.995 & 0.075 & 26.01 & 0.887 & 0.096 & 23.48 & 1.54$\times$ \\
        + RegionE & \TS\&\TT & \underline{8.477} & \underline{8.135} & \underline{0.054} & \underline{30.01} & \underline{0.928} & \underline{0.062} & 15.44 & 2.34$\times$ \\
        \rowcolor{lightgreen}
        + \ours{} (Ours) & \TS\&\TT & \textbf{8.517} & \textbf{8.186} & \textbf{0.031} & \textbf{30.77} & \textbf{0.936} & \textbf{0.049} & \textbf{14.25} & \textbf{2.54$\times$} \\
        \bottomrule
    \end{tabular}
    }
\end{table}

\begin{figure}[t]
    \centering
    \includegraphics[width=1.0\linewidth]{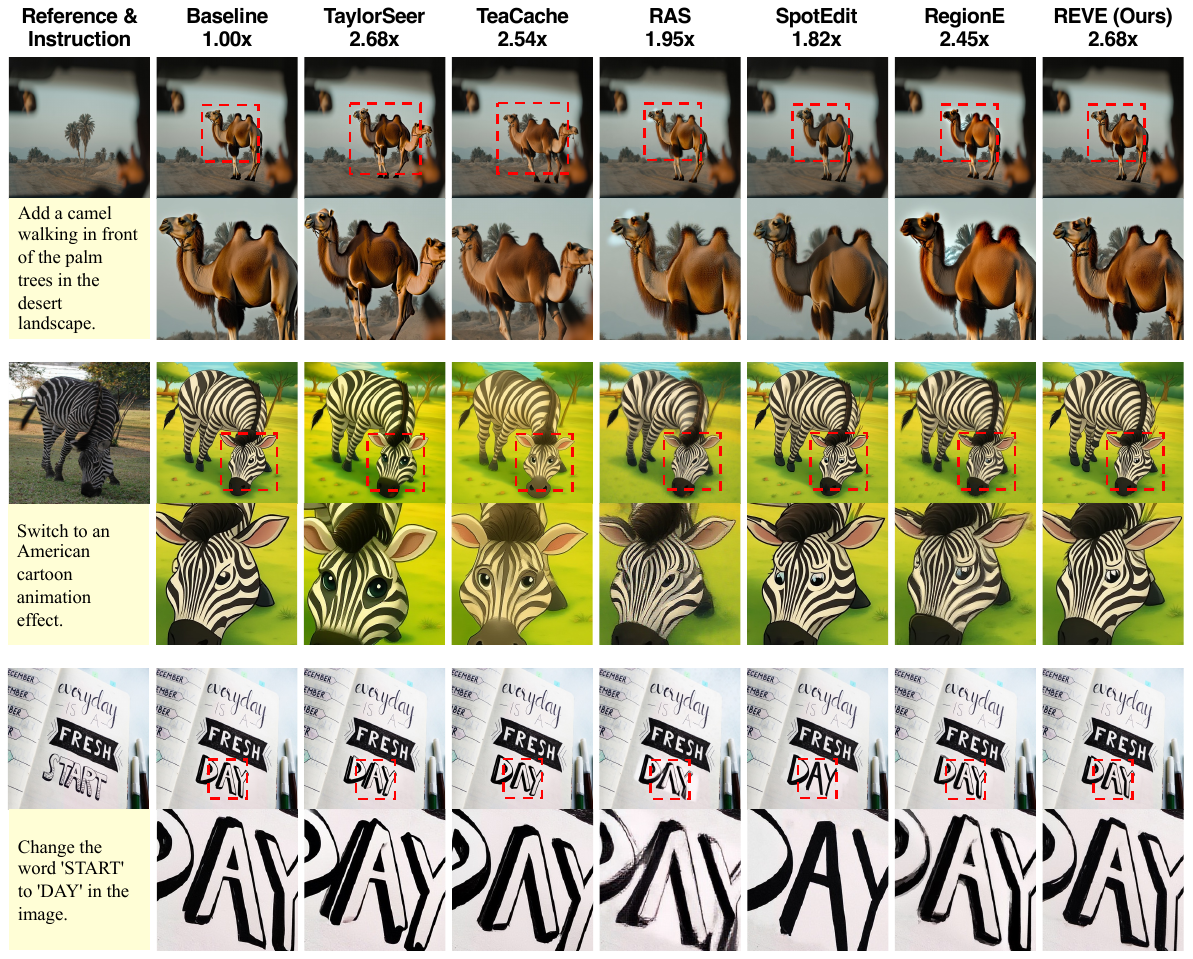}
    \caption{\textbf{Qualitative comparison of acceleration methods.} Red boxes indicate regions enlarged for detail comparison. Our method preserves structural coherence, color consistency, and fine details while achieving a $2.68\times$ speedup over the unaccelerated baseline.}
    \label{fig:visualization}
\end{figure}

\subsection{Experimental settings}

\textbf{IIE models and acceleration methods.}
We evaluate \ours{} on three open-source IIE models built on flow-matching DiTs: Step1X-Edit~\citep{liu2025step1x}, Boogu-Image-0.1-Edit~\citep{chen2026boogu}, and LongCat-Image-Edit~\citep{team2025longcat}.
We compare against five representative training-free acceleration methods: TaylorSeer~\citep{liu2025reusing}, TeaCache~\citep{liu2025timestep}, RAS~\citep{liu2026region}, SpotEdit~\citep{qin2026spotedit}, and RegionE~\citep{chen2025regione}.
Of these, SpotEdit and RegionE specifically target IIE, with RegionE jointly exploiting spatial and temporal redundancies.

\textbf{Datasets and evaluation metrics.}
We evaluate on GEdit-Bench~\citep{liu2025step1x}, which contains 606 real-world image-instruction pairs across 11 editing tasks, and GIE-Bench~\citep{qian2025gie}, which contains over 1000 pairs spanning natural and synthetic images across 9 tasks.
Following Step1X-Edit~\citep{liu2025step1x}, we assess Semantic Consistency (SC) for instruction following and Perceptual Quality (PQ) for visual naturalness and absence of artifacts.
Both metrics are scored from 0 to 10 using Qwen3-VL-8B-Instruct~\citep{bai2025qwen3vl}.
We additionally evaluate Detail Fidelity (DF) to assess detail preservation.
DF is computed as the absolute log-ratio of the mean luminance gradient magnitudes of the accelerated and unaccelerated results within the edit region, with lower scores indicating better fidelity (see Appendix~\ref{app:detail_fidelity}).
We also report PSNR, SSIM~\citep{wang2004image}, and LPIPS~\citep{zhang2018unreasonable} against the unaccelerated results to measure pixel-level, structural, and perceptual fidelity.

\textbf{Implementation details.}
Following RegionE, we adopt 28 denoising steps and retain its full-image evaluation schedule: six initial steps for stabilization, one intermediate step to update the key-value cache, and two final steps for smoothing.
Since our method focuses on how to approximate velocities at skipped timesteps rather than when to skip, we employ a fixed schedule for edit-region evaluations, at steps $\{9,12\}$ before and $\{20,24\}$ after the cache update.
We set $\tau=0.82$ and $\gamma=0.5$ across all models and benchmarks.
We run Step1X-Edit (12B DiT) on RTX 4090 GPUs (48 GB), and Boogu-Image-0.1-Edit (10B DiT) and LongCat-Image-Edit (6B DiT) on A100 GPUs (40 GB).
Latency is measured on a single GPU with a batch size of 1.

\subsection{Comparison with state-of-the-art methods}

\textbf{Quantitative comparison.}
Tab.~\ref{tab:quantitative_comparison} presents quantitative comparison results on GEdit-Bench, with GIE-Bench results provided in Tab.~\ref{tab:quantitative_comparison_gie} of Appendix~\ref{app:comparison_results}.
Across all three models and both benchmarks, \ours{} achieves the best scores on all six editing quality metrics among the compared acceleration methods with equal or higher speedups ($2.54$--$2.73\times$).
Compared with unaccelerated models, the SC and PQ scores of \ours{} deviate by at most $0.059$ and $0.057$, respectively, indicating that instruction following and perceptual quality are largely preserved.
Compared with RegionE, which also exploits spatial and temporal redundancies, \ours{} consistently improves editing quality at lower latency.
For instance, on Step1X-Edit with GEdit-Bench, \ours{} reduces DF from $0.068$ to $0.046$ and LPIPS from $0.060$ to $0.049$, while increasing PSNR from $30.84$ to $31.79$ and speedup from $2.45\times$ to $2.68\times$.
In this setting, TaylorSeer achieves the same speedup but yields the highest DF ($0.141$) and lowest PSNR ($25.44$) among the compared methods.

\textbf{Qualitative comparison.}
Fig.~\ref{fig:visualization} shows qualitative comparisons on Step1X-Edit across object addition, global stylization, and text replacement.
TaylorSeer and TeaCache introduce an additional camel head in object addition and noticeably shift the zebra's colors from the unaccelerated baseline in global stylization.
For text replacement, RAS blurs the letter strokes, while RegionE produces irregular letter boundaries.
SpotEdit produces visually clean results but alters the outlined lettering style.
In comparison, \ours{} preserves structural coherence, color fidelity, and sharp letter boundaries at a $2.68\times$ speedup.
We further report a human evaluation of detail, non-edit preservation, and overall editing quality in Appendix~\ref{app:human_study}.

\begin{figure}[t]
    \centering
    \includegraphics[width=\linewidth]{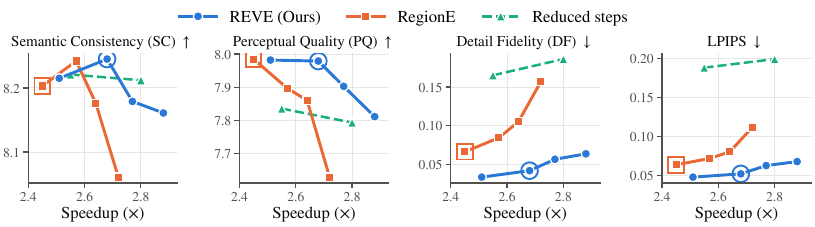}
    \caption{\textbf{Quality--latency curves.} We vary the number of edit-region evaluations for \ours{}, the skipping threshold for RegionE, and the number of sampling steps for the unaccelerated model to achieve different speedups. Hollow markers indicate the default settings of \ours{} and RegionE.}
    \label{fig:quality_latency}
\end{figure}

\textbf{Quality--latency curves.}
To examine whether the advantage of \ours{} holds under different speedup levels, we conduct experiments with Step1X-Edit on a 330-sample subset of GEdit-Bench.
We vary the number of edit-region evaluations for \ours{} ($2$, $3$, $4$, or $6$), the skipping threshold for RegionE, and the number of sampling steps for the unaccelerated model.
As shown in Fig.~\ref{fig:quality_latency}, \ours{} achieves lower DF and LPIPS than RegionE across all evaluated speedups while maintaining comparable or higher SC and PQ.
As speedup increases, RegionE's performance declines sharply across all four metrics, while \ours{} degrades more gradually and retains much of its editing quality.
This trend is consistent with extrapolation compensating for greater changes in velocity as the interval between model evaluations increases (Sec.~\ref{sec:temporal_acceleration}).
In comparison, reducing the number of sampling steps largely preserves SC but substantially lowers PQ and increases both DF and LPIPS.
At $2.88\times$ speedup, \ours{} achieves DF and LPIPS values approximately one-third of the corresponding values for the 10-step model at $2.80\times$ speedup.
These results show that \ours{} offers a more favorable quality--latency trade-off across the evaluated speedups.

\subsection{Ablation studies}
We ablate the main components of our framework, the extrapolation increment, and the integration with adaptive timestep skipping, using Step1X-Edit on GEdit-Bench unless otherwise specified.
Additional ablations on the threshold $\tau$, the extrapolation strength $\gamma$, and the extrapolation order are provided in Appendices~\ref{app:threshold}, \ref{app:gamma}, and~\ref{app:order}, respectively.

\begin{table}[t]
    \centering
    \caption{\textbf{Ablation of spatial and temporal acceleration.} ``S.A.'' and ``T.A.'' denote spatial acceleration and temporal acceleration. ``T.A.'' is specified by approximation strategies in ``non-edit/edit'' regions, with ``R'', ``E'', and ``A'' representing reuse, linear extrapolation, and adaptive extrapolation. ``Pert.'' denotes perturbation of the edit-region extrapolation increment, where ``D'' represents randomizing token directions and ``M'' represents shuffling magnitudes across tokens. Best and second-best results among rows 3--6 are in \textbf{bold} and \underline{underlined}.}
    \label{tab:ablation}
    \small
    \setlength{\tabcolsep}{4pt}
    \resizebox{\textwidth}{!}{%
    \begin{tabular}{c|ccc|*{6}{C{1.1cm}}|*{2}{C{1.1cm}}}
        \toprule
        \multirow{2}{*}{\textbf{No.}} & \multirow{2}{*}{\textbf{S.A.}} & \multirow{2}{*}{\textbf{T.A.}} & \multirow{2}{*}{\textbf{Pert.}} & \multicolumn{6}{c|}{\textbf{Editing Quality}} & \multicolumn{2}{c}{\textbf{Editing Efficiency}} \\
        \cmidrule(lr){5-10} \cmidrule(lr){11-12}
         &  &  &  & SC $\uparrow$ & PQ $\uparrow$ & DF $\downarrow$ & PSNR $\uparrow$ & SSIM $\uparrow$ & LPIPS $\downarrow$ & Lat. $\downarrow$ & Spd. $\uparrow$ \\
        \midrule
        \rowcolor{lightgray}
        1 & \xmark & \xmark & -- & 8.287 & 8.107 & 0.000 & -- & -- & -- & 79.11 & 1.00$\times$ \\
        2 & \cmark & \xmark & -- & 8.243 & 8.059 & 0.037 & 32.07 & 0.953 & 0.043 & 44.95 & 1.76$\times$ \\
        \midrule
        3 & \cmark & R \,/\, R & -- & \underline{8.218} & \underline{8.036} & 0.073 & \underline{31.71} & 0.941 & 0.057 & \textbf{29.47} & \textbf{2.68$\times$} \\
        4 & \cmark & E \,/\, E & -- & 7.668 & 6.794 & 0.089 & 26.09 & 0.858 & 0.197 & \textbf{29.47} & \textbf{2.68$\times$} \\
        5 & \cmark & R \,/\, E & -- & 8.188 & 8.023 & \textbf{0.042} & 30.90 & \underline{0.942} & \underline{0.054} & \textbf{29.47} & \textbf{2.68$\times$} \\
        \rowcolor{lightgreen}
        6 & \cmark & R \,/\, A & -- & \textbf{8.238} & \textbf{8.050} & \underline{0.046} & \textbf{31.79} & \textbf{0.947} & \textbf{0.049} & \textbf{29.47} & \textbf{2.68$\times$} \\
        \midrule
        7 & \cmark & R \,/\, A & D & 8.224 & 8.013 & 0.073 & 31.70 & 0.941 & 0.057 & 29.47 & 2.68$\times$ \\
        8 & \cmark & R \,/\, A & M & 8.224 & 8.045 & 0.050 & 31.82 & 0.947 & 0.050 & 29.47 & 2.68$\times$ \\
        \bottomrule
    \end{tabular}%
    }
\end{table}

\begin{figure}[t]
    \centering
    \includegraphics[width=\linewidth]{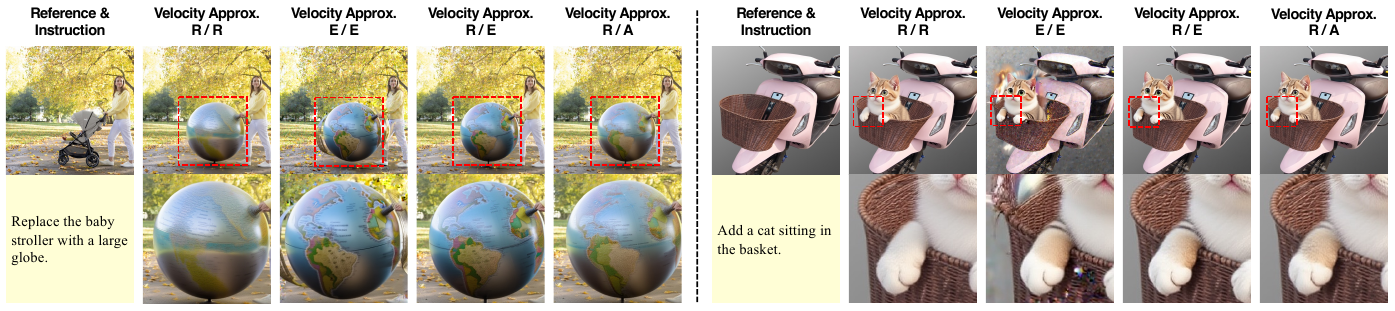}
    \caption{\textbf{Qualitative comparison of velocity approximation strategies.} ``R/R'' blurs details, ``E/E'' restores details in edit regions but introduces artifacts in non-edit regions, ``R/E'' and ``R/A'' retain details while keeping non-edit regions free of artifacts.}
    \label{fig:ablation_velocity}
\end{figure}

\textbf{Ablation of main components.}
Tab.~\ref{tab:ablation} evaluates the spatial and temporal acceleration components, with qualitative comparisons of velocity approximation strategies in Fig.~\ref{fig:ablation_velocity}.
Spatial acceleration alone achieves a $1.76\times$ speedup while largely preserving editing quality (row 2).
Adding temporal acceleration increases the speedup to $2.68\times$ across all approximation strategies (rows 3--6).
However, reusing velocities in both regions worsens DF from $0.037$ to $0.073$ and LPIPS from $0.043$ to $0.057$ (row 3).
The corresponding ``R/R'' results show blurred map detail on the globe and faded fur color on the cat's foreleg.
Extrapolating velocities in both regions restores these details, but the ``E/E'' results exhibit pronounced artifacts in the surrounding scene, particularly around the globe and on the basket, with PQ dropping to $6.794$ and LPIPS rising to $0.197$ (row 4).
Restricting extrapolation to the edit region retains the recovered details while suppressing artifacts in the non-edit region and achieves the lowest DF of $0.042$ among these strategies (row 5).
Adding temporal adaptivity (``R/A'') further improves SC from $8.188$ to $8.238$ and PQ from $8.023$ to $8.050$, and achieves the best PSNR, SSIM, and LPIPS among these strategies, with a competitive DF of $0.046$ at the same speedup (row 6).

\begin{table}[t]
    \centering
    \caption{\textbf{Replacing the components of \ours{} with their RegionE counterparts.} ``Region Part.'' denotes the criterion used for region partitioning: velocity agreement (\ours{}) or token-wise cosine similarity between the predicted clean image and the reference image (RegionE). ``Velocity Approx.'' denotes the edit-region velocity approximation at skipped timesteps: velocity extrapolation (\ours{}) or velocity rescaling (RegionE).}
    \label{tab:regione_replacement}
    \small
    \setlength{\tabcolsep}{4pt}
    \resizebox{\textwidth}{!}{%
    \begin{tabular}{c|ll|*{6}{C{1.1cm}}|*{2}{C{1.1cm}}}
        \toprule
        \multirow{2}{*}{\textbf{No.}} & \multirow{2}{*}{\textbf{Region Part.}} & \multirow{2}{*}{\textbf{Velocity Approx.}} & \multicolumn{6}{c|}{\textbf{Editing Quality}} & \multicolumn{2}{c}{\textbf{Editing Efficiency}} \\
        \cmidrule(lr){4-9} \cmidrule(lr){10-11}
         &  &  & SC $\uparrow$ & PQ $\uparrow$ & DF $\downarrow$ & PSNR $\uparrow$ & SSIM $\uparrow$ & LPIPS $\downarrow$ & Lat. $\downarrow$ & Spd. $\uparrow$ \\
        \midrule
        1 & \ours{} & RegionE & \underline{8.206} & 8.025 & 0.070 & 31.73 & 0.942 & 0.056 & 29.47 & 2.68$\times$ \\
        2 & RegionE & \ours{} & 8.188 & \underline{8.026} & \underline{0.047} & \textbf{31.81} & \underline{0.946} & \underline{0.051} & 29.47 & 2.68$\times$ \\
        \rowcolor{lightgreen}
        3 & \ours{} & \ours{} & \textbf{8.238} & \textbf{8.050} & \textbf{0.046} & \underline{31.79} & \textbf{0.947} & \textbf{0.049} & 29.47 & 2.68$\times$ \\
        \bottomrule
    \end{tabular}%
    }
\end{table}

\textbf{Comparison with RegionE's components.}
We replace our region partitioning and velocity approximation with their counterparts from RegionE~\citep{chen2025regione}, one at a time, to isolate each component's contribution to the gains over RegionE.
The same fixed evaluation schedule is applied to all variants in Tab.~\ref{tab:regione_replacement}, yielding identical latencies.
The ablation results show that these two components improve different aspects of editing quality.
Compared with RegionE's velocity rescaling, our velocity extrapolation primarily improves detail fidelity, reducing DF from $0.070$ to $0.046$ and LPIPS from $0.056$ to $0.049$ (rows 1 and 3).
These gains are consistent with our finding that extrapolation-derived directions, which rescaling leaves unchanged, drive much of the detail improvement (Tab.~\ref{tab:ablation}).
Our velocity-agreement criterion mainly improves instruction following and perceptual quality, raising SC from $8.188$ to $8.238$ and PQ from $8.026$ to $8.050$ (rows 2 and 3).
These improvements align with the higher localization precision reported in Appendix~\ref{app:localization}.
With both components enabled, \ours{} achieves the best results on five of the six quality metrics at the same latency.
Therefore, both proposed components contribute to the advantages of \ours{} over RegionE, and their complementary effects together account for its overall improvement.

\textbf{Ablation of the extrapolation increment.}
We examine the contributions of increment direction and magnitude through two perturbations in the edit region: randomizing each token's increment direction while preserving its magnitude, and shuffling magnitudes across tokens while preserving their directions.
As shown in Tab.~\ref{tab:ablation}, direction randomization worsens DF from $0.046$ to $0.073$ and LPIPS from $0.049$ to $0.057$ (rows 6 and 7), degrading both metrics to the levels of velocity reuse (row 3).
In contrast, magnitude shuffling retains most of the improvement over reuse, with DF and LPIPS both at $0.050$ (row 8).
These results suggest that extrapolation-derived directions drive much of the detail improvement, while token-specific magnitudes further enhance it.

\begin{table}[tb]
    \centering
    \caption{\textbf{Integration with adaptive timestep skipping.} Rows marked with $\dagger$ use TeaCache's adaptive skipping strategy in place of \ours{}'s fixed schedule.}
    \label{tab:teacache_integration}
    \small
    \setlength{\tabcolsep}{3pt}
    \resizebox{\textwidth}{!}{%
    \begin{tabular}{l|l|*{6}{C{1.2cm}}|*{2}{C{1.2cm}}}
        \toprule
        \multirow{2}{*}{\textbf{Benchmark}} & \multirow{2}{*}{\textbf{Method}} & \multicolumn{6}{c|}{\textbf{Editing Quality}} & \multicolumn{2}{c}{\textbf{Editing Efficiency}} \\
        \cmidrule(lr){3-8} \cmidrule(lr){9-10}
         & & SC $\uparrow$ & PQ $\uparrow$ & DF $\downarrow$ & PSNR $\uparrow$ & SSIM $\uparrow$ & LPIPS $\downarrow$ & Lat. $\downarrow$ & Spd. $\uparrow$ \\
        \midrule
        \multirow{2}{*}{GEdit-Bench} & TeaCache~\citep{liu2025timestep} & 8.215 & 7.983 & 0.119 & 26.65 & 0.879 & 0.131 & \textbf{31.14} & \textbf{2.54$\times$} \\
         & TeaCache w/ \ours{}$\dagger$ & \textbf{8.221} & \textbf{8.051} & \textbf{0.039} & \textbf{31.98} & \textbf{0.950} & \textbf{0.047} & 31.50 & 2.51$\times$ \\
        \midrule
        \multirow{2}{*}{GIE-Bench} & TeaCache~\citep{liu2025timestep} & 8.113 & 8.510 & 0.105 & 29.16 & 0.921 & 0.076 & 31.03 & 2.55$\times$ \\
         & TeaCache w/ \ours{}$\dagger$ & \textbf{8.173} & \textbf{8.567} & \textbf{0.043} & \textbf{32.69} & \textbf{0.952} & \textbf{0.034} & \textbf{29.99} & \textbf{2.63$\times$} \\
        \bottomrule
    \end{tabular}%
    }
\end{table}

\textbf{Effectiveness beyond fixed skipping.}
To assess whether the benefits of our framework extend beyond a fixed schedule, we replace its skipping schedule with TeaCache's adaptive skipping strategy.
As shown in Tab.~\ref{tab:teacache_integration}, the integrated variant improves all six quality metrics over TeaCache on both benchmarks at comparable inference cost.
For instance, DF decreases from $0.119$ to $0.039$ on GEdit-Bench and from $0.105$ to $0.043$ on GIE-Bench.
These results suggest that our velocity approximation method remains effective under adaptive skipping strategies.
\section{Conclusion}
\label{sec:conclusion}

We presented \ours{}, a training-free framework for accelerating IIE models.
Our analysis shows that velocity extrapolation recovers fine details in edit regions but introduces artifacts in non-edit regions, while velocity reuse preserves non-edit content.
Guided by this finding, \ours{} identifies edit regions via velocity agreement, reuses velocities in non-edit regions, and applies progressively stronger extrapolation in edit regions as denoising advances.
Across three IIE models and two benchmarks, \ours{} achieves comparable or faster speedups while attaining the best editing quality among the compared methods.
Limitations and future work are discussed in Appendix~\ref{app:limitations}.

\appendix
\clearpage
\etocdepthtag.toc{mtappendix}
\etocsettagdepth{mtmain}{none}
\etocsettagdepth{mtappendix}{subsection}
\renewcommand{\contentsname}{Appendix contents}
{\hypersetup{linkcolor=black}\tableofcontents}
\clearpage

\section{Algorithm}
\label{app:algorithm}

Algorithm~\ref{alg:reve} summarizes the inference procedure of \ours{}.
Timesteps are divided into full-image evaluations $\mathcal{T}_{\mathrm{full}}$, edit-region evaluations $\mathcal{T}_{\mathrm{edit}}$, and skipped timesteps $\mathcal{S}$, and the mask is computed at partition timesteps $\mathcal{T}_{\mathrm{part}}\subseteq\mathcal{T}_{\mathrm{full}}$.
We denote by $t_{\mathrm{full}}$ and $t_{\mathrm{part}}$ the most recent full-image evaluation and partition timesteps, by $\tilde{\mathbf{v}}(t)$ the velocity used in the Euler update, and by superscripts $E$ and $N$ the edit and non-edit tokens under $M(t_{\mathrm{part}})$.
In the default schedule (Sec.~\ref{sec:experiments}), $\mathcal{T}_{\mathrm{full}}$ comprises steps $1$--$6$, $16$, $27$, and $28$, $\mathcal{T}_{\mathrm{edit}}$ comprises steps $9$, $12$, $20$, and $24$, and $\mathcal{T}_{\mathrm{part}}$ comprises steps $6$ and $16$.

\begin{algorithm}[t]
\caption{Inference with \ours{}}
\label{alg:reve}
\small
\begin{algorithmic}[1]
\Require Reference image $\mathbf{x}_{\mathrm{ref}}$, instruction $\mathbf{x}_{\mathrm{txt}}$, initial noise $\mathbf{x}_1$, timesteps $0=t_0<t_1<\cdots<t_T=1$, schedule $(\mathcal{T}_{\mathrm{full}},\mathcal{T}_{\mathrm{edit}},\mathcal{T}_{\mathrm{part}})$, threshold $\tau$, extrapolation strength $\gamma$
\Ensure Edited image $\mathbf{x}_0$
\State $\mathbf{x}(t_T)\gets\mathbf{x}_1$
\For{$i=T,T-1,\ldots,1$}
    \State $t\gets t_i$
    \If{$t\in\mathcal{T}_{\mathrm{full}}$} \Comment{Full-image evaluation}
        \State Predict $\mathbf{v}_\theta(t)$ from $\mathbf{x}(t)$, $\mathbf{x}_{\mathrm{ref}}$, and $\mathbf{x}_{\mathrm{txt}}$
        \State Cache the keys and values of $\mathbf{x}_{\mathrm{ref}}$ and $\mathbf{x}(t)$
        \If{$t\in\mathcal{T}_{\mathrm{part}}$} \Comment{Region partitioning, Sec.~\ref{sec:region_partitioning}}
            \State $\mathbf{v}_{\mathrm{ref}}(t)\gets(\mathbf{x}(t)-\mathbf{x}_{\mathrm{ref}})/t$
            \State Compute $A(t)$ by Eq.~\ref{eq:score};\; $M(t)\gets\mathbf{1}[A(t)<\tau]$;\; $t_{\mathrm{part}}\gets t$
        \EndIf
        \State $\tilde{\mathbf{v}}(t)\gets\mathbf{v}_\theta(t)$;\; $t_{\mathrm{full}}\gets t$
    \ElsIf{$t\in\mathcal{T}_{\mathrm{edit}}$} \Comment{Edit-region evaluation, Sec.~\ref{sec:spatial_acceleration}}
        \State Split $\mathbf{x}(t)$ into $\mathbf{x}^E(t)$ and $\mathbf{x}^N(t)$ by $M(t_{\mathrm{part}})$
        \State Predict $\mathbf{v}_\theta^E(t)$ from $\mathbf{x}^E(t)$ and $\mathbf{x}_{\mathrm{txt}}$, attending to the cached keys and values of $\mathbf{x}_{\mathrm{ref}}$ and $\mathbf{x}^N(t_{\mathrm{full}})$
        \State $\tilde{\mathbf{v}}^E(t)\gets\mathbf{v}_\theta^E(t)$;\; $\tilde{\mathbf{v}}^N(t)\gets\mathbf{v}_\theta^N(t_{\mathrm{full}})$
    \Else \Comment{Skipped timestep, Sec.~\ref{sec:temporal_acceleration}}
        \State $\alpha(t)\gets(1-t)^{\gamma}$ \Comment{Eq.~\ref{eq:adaptive}}
        \State $\mathbf{v}_\delta^E(t)\gets\frac{t-t^{(1)}}{t^{(1)}-t^{(2)}}\bigl(\tilde{\mathbf{v}}^E(t^{(1)})-\tilde{\mathbf{v}}^E(t^{(2)})\bigr)$ \Comment{Eq.~\ref{eq:velocity_increment}}
        \State $\tilde{\mathbf{v}}^E(t)\gets\tilde{\mathbf{v}}^E(t^{(1)})+\alpha(t)\,\mathbf{v}_\delta^E(t)$ \Comment{Extrapolation, Eq.~\ref{eq:velocity_extrapolation}}
        \State $\tilde{\mathbf{v}}^N(t)\gets\mathbf{v}_\theta^N(t_{\mathrm{full}})$ \Comment{Reuse}
    \EndIf
    \If{$t\notin\mathcal{S}$}
        \State $t^{(2)}\gets t^{(1)}$;\; $t^{(1)}\gets t$ \Comment{Update evaluation history}
    \EndIf
    \State $\mathbf{x}(t_{i-1})\gets\mathbf{x}(t)-(t-t_{i-1})\,\tilde{\mathbf{v}}(t)$ \Comment{Eq.~\ref{eq:euler}}
\EndFor
\State \Return $\mathbf{x}(t_0)$
\end{algorithmic}
\end{algorithm}

\section{Frequency-domain analysis}
\label{app:frequency_analysis}

We provide details for the frequency-domain analysis in Sec.~\ref{sec:temporal_acceleration} and Fig.~\ref{fig:analysis} (c)--(d).
Let $\mathcal{S}$ denote the set of skipped timesteps.
At each $t\in\mathcal{S}$, we analyze three quantities: the predicted velocity $\mathbf{v}_\theta(t)$, the extrapolation increment $\mathbf{v}_\delta(t)$ in Eq.~\ref{eq:velocity_increment}, and the temporal variation $\mathbf{v}_\delta^*(t)=\mathbf{v}_\theta(t)-\mathbf{v}_\theta(t^{(1)})$, where $t^{(1)}$ is the most recent evaluation timestep before $t$.
For each quantity, we reshape its $L$ tokens into their $H \times W$ spatial layout ($L = HW$) and apply a two-dimensional Fourier transform to each channel over the entire image.
We then normalize radial frequencies by their maximum value on the discrete Fourier grid and divide $[0,1]$ into eight equal-width, non-overlapping bands, indexed by $f\in\{1,\ldots,8\}$ in ascending order of frequency.
The band-pass operator is defined as:
\begin{equation}
    [\cdot]_f = \mathcal{F}^{-1}\!\left(B_f\odot\mathcal{F}(\cdot)\right),
\end{equation}
where $\mathcal{F}$ and $\mathcal{F}^{-1}$ denote the two-dimensional Fourier transform and its inverse, $B_f$ is the binary indicator of band $f$, and $\odot$ denotes elementwise multiplication.
We apply the band-pass filter before restricting each quantity to the edit region.
All norms below are computed over the filtered quantities within the edit region, across all of its tokens and channels.

The \emph{relative temporal variation} measures, in each band, the magnitude of the component missed by velocity reuse relative to that of the predicted velocity:
\begin{equation}
    R_f(t)=\frac{\|[\mathbf{v}_\delta^*(t)]_f\|_2}
    {\|[\mathbf{v}_\theta(t)]_f\|_2},
    \quad
    R_f=\frac{1}{|\mathcal{S}|}\sum_{t\in\mathcal{S}}R_f(t).
\end{equation}
A larger $R_f$ indicates that velocity reuse neglects a larger relative change in band $f$.

To compare the distribution of energy across bands, we define the \emph{fractional energy} of a quantity at a timestep as:
\begin{equation}
    E_f(\cdot)=\frac{\|[\cdot]_f\|_2^2}
    {\sum_{f'=1}^{8}\|[\cdot]_{f'}\|_2^2}.
\end{equation}
We compute $E_f$ separately for $\mathbf{v}_\theta(t)$, $\mathbf{v}_\delta(t)$, and $\mathbf{v}_\delta^*(t)$, and average it over $t\in\mathcal{S}$.
This normalization allows their frequency profiles to be compared independently of their overall magnitudes.

\section{Detail fidelity}
\label{app:detail_fidelity}

Detail Fidelity (DF) measures how acceleration affects fine-detail strength in the edited image.
It compares the mean luminance gradient magnitudes of accelerated and unaccelerated outputs from the same model within the edit region.
The metric penalizes both attenuation (e.g., blurred textures) and amplification (e.g., spurious artifacts) of gradient strength relative to the unaccelerated output.

We construct pseudo ground-truth masks only for local editing tasks.
Specifically, for each instruction, we extract the target phrase using Qwen3-VL~\citep{bai2025qwen3vl}.
We then localize the target with GroundingDINO~\citep{liu2024grounding} and segment it with SAM2~\citep{ravi2025sam2}.
We apply both models to the unaccelerated edited image for added objects, to the reference image for removed objects, and to both images for all other local edits~\cite{he2026rethinking}.
The final mask is constructed from the union of the resulting segments.

Let $I_{\text{acc}}, I_{\text{unacc}} \in \mathbb{R}^{H \times W \times 3}$ denote the accelerated and unaccelerated RGB outputs, respectively.
Let $\Omega_{\text{edit}}\subseteq\{1,\ldots,H\}\times\{1,\ldots,W\}$ denote the edit region defined by the pseudo ground-truth mask.
For each output $I\in\{I_{\text{acc}},I_{\text{unacc}}\}$, the luminance at pixel $p$ is:
\begin{equation}
    Y_I(p)=0.299 I_R(p)+0.587 I_G(p)+0.114 I_B(p),
\end{equation}
where $I_R$, $I_G$, and $I_B$ denote RGB channel intensities on the $[0,255]$ scale.
The mean luminance gradient magnitude within the edit region is:
\begin{equation}
    G(I;\Omega_{\text{edit}})
    =\frac{1}{|\Omega_{\text{edit}}|}
    \sum_{p\in\Omega_{\text{edit}}}
    \sqrt{\bigl(D_xY_I(p)\bigr)^2+\bigl(D_yY_I(p)\bigr)^2},
\end{equation}
where $D_x$ and $D_y$ denote horizontal and vertical finite differences with unit pixel spacing.
We define DF as the absolute log-ratio of the two mean gradient magnitudes:
\begin{equation}
    \text{DF}(I_{\text{acc}},I_{\text{unacc}};\Omega_{\text{edit}})
    =\left|
    \ln\frac{\max\{G(I_{\text{acc}};\Omega_{\text{edit}}),\epsilon\}}
    {\max\{G(I_{\text{unacc}};\Omega_{\text{edit}}),\epsilon\}}
    \right|,
\end{equation}
where $\epsilon>0$ is a small constant for numerical stability.
The absolute log-ratio assigns the same penalty to a ratio and its reciprocal, so that relative increases and decreases in gradient strength are penalized symmetrically.
A lower DF indicates that the accelerated output more closely matches the unaccelerated output in mean gradient magnitude within the edit region; DF is zero when the two magnitudes are equal.

\begin{table}[t]
    \centering
    \caption{\textbf{Edit-region fidelity.} PSNR, SSIM, and LPIPS are computed within the pseudo ground-truth edit region against the unaccelerated results.}
    \label{tab:edit_region_fidelity}
    \small
    \setlength{\tabcolsep}{4pt}
    \begin{tabular}{ll|ccc|ccc}
        \toprule
        \multirow{2}{*}{\textbf{Model}} & \multirow{2}{*}{\textbf{Benchmark}} & \multicolumn{3}{c|}{RegionE} & \multicolumn{3}{c}{\ours{}} \\
        \cmidrule(lr){3-5} \cmidrule(lr){6-8}
         & & PSNR $\uparrow$ & SSIM $\uparrow$ & LPIPS $\downarrow$ & PSNR $\uparrow$ & SSIM $\uparrow$ & LPIPS $\downarrow$ \\
        \midrule
        \multirow{2}{*}{Step1X-Edit} & GEdit-Bench & 26.36 & 0.879 & 0.076 & 27.45 & 0.897 & 0.062 \\
         & GIE-Bench & 25.80 & 0.856 & 0.078 & 26.49 & 0.868 & 0.066 \\
        \midrule
        \multirow{2}{*}{Boogu-Image-0.1-Edit} & GEdit-Bench & 28.60 & 0.905 & 0.051 & 29.51 & 0.916 & 0.042 \\
         & GIE-Bench & 26.91 & 0.869 & 0.056 & 27.93 & 0.884 & 0.048 \\
        \midrule
        \multirow{2}{*}{LongCat-Image-Edit} & GEdit-Bench & 26.51 & 0.886 & 0.063 & 27.39 & 0.902 & 0.050 \\
         & GIE-Bench & 25.93 & 0.867 & 0.058 & 26.97 & 0.886 & 0.047 \\
        \bottomrule
    \end{tabular}
\end{table}

Since DF compares only mean gradient magnitudes, it cannot determine whether edges and textures are reproduced at the correct locations.
We therefore complement DF with PSNR, SSIM, and LPIPS computed within the edit region in Tab.~\ref{tab:edit_region_fidelity}.
Unlike DF, PSNR and SSIM measure pixel-level and structural alignment, while LPIPS measures perceptual similarity.
\ours{} outperforms RegionE on all three metrics for all three models and both benchmarks.
For example, LPIPS decreases from $0.076$ to $0.062$ on Step1X-Edit with GEdit-Bench.
These consistent gains indicate that the lower DF of \ours{} reflects more accurate detail reconstruction within the edit region.

\section{GIE-Bench comparison results}
\label{app:comparison_results}

\begin{table}[t]
    \centering
    \caption{\textbf{Comparison of editing quality and inference efficiency on GIE-Bench.} Notation follows Tab.~\ref{tab:quantitative_comparison}. PSNR, SSIM, and LPIPS are computed against the unaccelerated results of the same model. Best and second-best results among acceleration methods are shown in \textbf{bold} and \underline{underlined}, respectively.}
    \label{tab:quantitative_comparison_gie}
    \setlength{\tabcolsep}{4pt}
    \resizebox{\linewidth}{!}{
    \small
    \begin{tabular}{l@{\hspace{3pt}}l|*{6}{C{1.1cm}}|*{2}{C{1.1cm}}}
        \toprule
        \multirow{2}{*}{\textbf{Method}} & \multirow{2}{*}{\textbf{Type}} & \multicolumn{6}{c|}{\textbf{Editing Quality}} & \multicolumn{2}{c}{\textbf{Editing Efficiency}} \\
        \cmidrule(lr){3-8} \cmidrule(lr){9-10}
         & & SC $\uparrow$ & PQ $\uparrow$ & DF $\downarrow$ & PSNR $\uparrow$ & SSIM $\uparrow$ & LPIPS $\downarrow$ & Lat. $\downarrow$ & Spd. $\uparrow$ \\
        \midrule
        \rowcolor{lightgray}
        \multicolumn{2}{l|}{Step1X-Edit} & 8.205 & 8.581 & 0.000 & -- & -- & -- & 79.03 & 1.00$\times$ \\
        + TaylorSeer & \TF & 8.100 & 8.467 & 0.116 & 27.37 & 0.907 & 0.087 & \underline{29.50} & \underline{2.68$\times$} \\
        + TeaCache & \TT & 8.113 & 8.510 & 0.105 & 29.16 & 0.921 & 0.076 & 31.03 & 2.55$\times$ \\
        + RAS & \TS & 8.051 & 8.399 & 0.084 & 28.65 & 0.895 & 0.090 & 40.50 & 1.95$\times$ \\
        + SpotEdit & \TS & 7.959 & 8.466 & 0.159 & 27.63 & 0.920 & 0.070 & 36.28 & 2.18$\times$ \\
        + RegionE & \TS\&\TT & \underline{8.162} & \underline{8.520} & \underline{0.061} & \underline{32.02} & \underline{0.947} & \underline{0.040} & 29.93 & 2.64$\times$ \\
        \rowcolor{lightgreen}
        + \ours{} (Ours) & \TS\&\TT & \textbf{8.188} & \textbf{8.554} & \textbf{0.045} & \textbf{32.56} & \textbf{0.951} & \textbf{0.035} & \textbf{28.93} & \textbf{2.73$\times$} \\
        \midrule
        \rowcolor{lightgray}
        \multicolumn{2}{l|}{Boogu-Image-0.1-Edit} & 8.508 & 8.470 & 0.000 & -- & -- & -- & 97.46 & 1.00$\times$ \\
        + TaylorSeer & \TF & 8.136 & 8.146 & 0.274 & 24.01 & 0.847 & 0.147 & 41.95 & 2.32$\times$ \\
        + TeaCache & \TT & \underline{8.448} & 8.447 & 0.082 & 30.49 & 0.940 & 0.045 & 40.66 & 2.40$\times$ \\
        + RAS & \TS & 8.278 & 8.205 & 0.095 & 27.40 & 0.881 & 0.091 & 45.88 & 2.12$\times$ \\
        + SpotEdit & \TS & 8.345 & 8.393 & 0.077 & 27.66 & 0.879 & 0.080 & 52.74 & 1.85$\times$ \\
        + RegionE & \TS\&\TT & \underline{8.448} & \underline{8.452} & \underline{0.047} & \underline{32.31} & \underline{0.946} & \underline{0.035} & \underline{37.78} & \underline{2.58$\times$} \\
        \rowcolor{lightgreen}
        + \ours{} (Ours) & \TS\&\TT & \textbf{8.474} & \textbf{8.476} & \textbf{0.033} & \textbf{33.22} & \textbf{0.951} & \textbf{0.030} & \textbf{36.63} & \textbf{2.66$\times$} \\
        \midrule
        \rowcolor{lightgray}
        \multicolumn{2}{l|}{LongCat-Image-Edit} & 8.717 & 8.684 & 0.000 & -- & -- & -- & 36.18 & 1.00$\times$ \\
        + TaylorSeer & \TF & 8.498 & 8.555 & 0.089 & 26.16 & 0.888 & 0.090 & 14.77 & 2.45$\times$ \\
        + TeaCache & \TT & 8.631 & \underline{8.628} & 0.090 & 25.89 & 0.886 & 0.093 & \underline{14.32} & \underline{2.53$\times$} \\
        + RAS & \TS & 8.490 & 8.352 & 0.083 & 25.60 & 0.836 & 0.130 & 19.68 & 1.84$\times$ \\
        + SpotEdit & \TS & 8.603 & 8.569 & 0.064 & 26.38 & 0.881 & 0.086 & 23.37 & 1.55$\times$ \\
        + RegionE & \TS\&\TT & \underline{8.653} & 8.625 & \underline{0.045} & \underline{30.36} & \underline{0.923} & \underline{0.052} & 15.00 & 2.41$\times$ \\
        \rowcolor{lightgreen}
        + \ours{} (Ours) & \TS\&\TT & \textbf{8.665} & \textbf{8.652} & \textbf{0.033} & \textbf{31.34} & \textbf{0.934} & \textbf{0.042} & \textbf{14.19} & \textbf{2.55$\times$} \\
        \bottomrule
    \end{tabular}
    }
\end{table}

Tab.~\ref{tab:quantitative_comparison_gie} presents quantitative comparison results on GIE-Bench~\citep{qian2025gie}, obtained under the same settings as in Sec.~\ref{sec:experiments}.
Consistent with the results on GEdit-Bench, \ours{} achieves the best scores on all six editing quality metrics and the highest speedup ($2.55$--$2.73\times$) among the compared acceleration methods for each of the three models.
The SC and PQ scores of \ours{} remain within $0.052$ and $0.032$ of the unaccelerated scores, respectively.
On Boogu-Image-0.1-Edit, \ours{} achieves a slightly higher PQ than the unaccelerated model ($8.476$ versus $8.470$).
Compared with RegionE~\citep{chen2025regione}, \ours{} improves all six editing quality metrics at lower latency across the three models, reducing DF by $26$--$30\%$.
For instance, on LongCat-Image-Edit, DF decreases from $0.045$ to $0.033$ and LPIPS from $0.052$ to $0.042$, while PSNR increases from $30.36$ to $31.34$ and speedup from $2.41\times$ to $2.55\times$.
On Step1X-Edit, TaylorSeer offers a similar speedup ($2.68\times$ versus $2.73\times$), but \ours{} achieves substantially lower DF ($0.045$ versus $0.116$) and higher PSNR ($32.56$ versus $27.37$).

\section[Paired uncertainty analysis of SC and PQ]{Paired uncertainty analysis of SC and PQ}
\label{app:paired_uncertainty_analysis}

\begin{table}[t]
    \centering
    \caption{\textbf{Paired differences between \ours{} and RegionE.} Each entry reports the mean per-sample difference (\ours{} minus RegionE) with its 95\% bootstrap confidence interval. Positive differences favor \ours{}.}
    \label{tab:paired_uncertainty_analysis}
    \small
    \setlength{\tabcolsep}{6pt}
    \begin{tabular}{ll|cc}
        \toprule
        \textbf{Model} & \textbf{Benchmark} & SC & PQ \\
        \midrule
        \multirow{2}{*}{Step1X-Edit} & GEdit-Bench & $+0.051$ \scriptsize{[$+0.000$, $+0.109$]} & $+0.019$ \scriptsize{[$-0.018$, $+0.054$]} \\
         & GIE-Bench & $+0.026$ \scriptsize{[$-0.050$, $+0.101$]} & $+0.034$ \scriptsize{[$+0.011$, $+0.058$]} \\
        \midrule
        \multirow{2}{*}{Boogu-Image-0.1-Edit} & GEdit-Bench & $+0.022$ \scriptsize{[$-0.026$, $+0.076$]} & $+0.018$ \scriptsize{[$-0.018$, $+0.053$]} \\
         & GIE-Bench & $+0.026$ \scriptsize{[$-0.013$, $+0.068$]} & $+0.024$ \scriptsize{[$+0.002$, $+0.045$]} \\
        \midrule
        \multirow{2}{*}{LongCat-Image-Edit} & GEdit-Bench & $+0.040$ \scriptsize{[$-0.013$, $+0.096$]} & $+0.051$ \scriptsize{[$+0.015$, $+0.087$]} \\
         & GIE-Bench & $+0.012$ \scriptsize{[$-0.030$, $+0.050$]} & $+0.027$ \scriptsize{[$+0.007$, $+0.049$]} \\
        \bottomrule
    \end{tabular}
\end{table}

To assess the stability of SC and PQ improvements over RegionE, we compute paired bootstrap 95\% confidence intervals of the per-sample differences between \ours{} and RegionE in Tab.~\ref{tab:paired_uncertainty_analysis}.
\ours{} yields positive mean differences in both SC and PQ for all three models on both benchmarks, and the PQ improvement is statistically significant in four of six settings.
The intervals are relatively wide because both methods remain close to the unaccelerated models and receive identical scores on most samples, so the mean differences are determined by a small fraction of samples.
Nevertheless, the consistent direction across all models and benchmarks indicates that the improvements are systematic rather than incidental.

\section[Computational overhead]{Computational overhead}
\label{app:overhead}

\begin{table}[t]
    \centering
    \caption{\textbf{Runtime and memory overheads of \ours{} on Step1X-Edit.} Percentages in parentheses are relative to the latency of \ours{} in Tab.~\ref{tab:quantitative_comparison} and its peak memory, listed in the last row.}
    \label{tab:overhead}
    \small
    \setlength{\tabcolsep}{6pt}
    \begin{tabular}{l|c|c}
        \toprule
        \textbf{Component} & \textbf{Runtime} & \textbf{Peak Memory} \\
        \midrule
        Region Partitioning & 2.87\,ms (0.010\%) & 1.0\,MiB (0.003\%) \\
        Velocity Extrapolation & 7.86\,ms (0.027\%) & 1.0\,MiB (0.003\%) \\
        \midrule
        \ours{} (total) & 29.47\,s & 36.47\,GiB \\
        \bottomrule
    \end{tabular}
\end{table}

Tab.~\ref{tab:overhead} shows the runtime and memory overheads of region partitioning and velocity extrapolation.
As both components operate on latent tensors and require no additional model evaluations, their combined runtime accounts for approximately $0.04\%$ of the total latency of \ours{}.
The memory overhead is also negligible for each component (less than $0.01\%$ of the peak memory): region partitioning requires only a reference velocity vector and an agreement score per token, while velocity extrapolation retains only one additional velocity field from the previous evaluation.

\section{Ablation of the threshold}
\label{app:threshold}

\begin{table}[t]
    \centering
    \caption{\textbf{Ablation of the threshold $\tau$.} Results are obtained using only spatial acceleration on a 330-sample subset of GEdit-Bench. The default setting is highlighted in green. Best and second-best results are shown in \textbf{bold} and \underline{underlined}, respectively.}
    \label{tab:threshold}
    \small
    \begin{tabular}{l|*{3}{C{1.2cm}}|C{1.2cm}}
        \toprule
        $\tau$ & PSNR $\uparrow$ & SSIM $\uparrow$ & LPIPS $\downarrow$ & Spd. $\uparrow$ \\
        \midrule
        0.70 & 30.75 & 0.935 & 0.066 & \textbf{1.95$\times$} \\
        0.74 & 31.21 & 0.943 & 0.057 & \underline{1.91$\times$} \\
        0.78 & 31.55 & 0.947 & 0.051 & 1.86$\times$ \\
        \rowcolor{lightgreen}
        0.82 & 31.80 & 0.950 & 0.047 & 1.82$\times$ \\
        0.86 & \underline{32.04} & \underline{0.952} & \underline{0.045} & 1.75$\times$ \\
        0.90 & \textbf{32.48} & \textbf{0.955} & \textbf{0.042} & 1.61$\times$ \\
        \bottomrule
    \end{tabular}
\end{table}

The threshold $\tau$ controls the extent of the edit region: tokens whose agreement scores (Eq.~\ref{eq:score}) fall below $\tau$ are identified as edit tokens, so increasing $\tau$ expands the edit region processed by the model.
We select the default $\tau=0.82$ by comparing the predicted masks with pseudo ground-truth masks (Appendix~\ref{app:detail_fidelity}) on the subject-replace task of GEdit-Bench.
Since GEdit-Bench provides no separate validation split, these samples are also used for evaluation; nevertheless, the same $\tau$ generalizes without retuning to GIE-Bench and to all three IIE models.
To assess sensitivity to $\tau$, we evaluate $\tau\in\{0.70,0.74,0.78,0.82,0.86,0.90\}$ on a 330-sample subset of GEdit-Bench comprising 30 samples from each of its 11 tasks, applying only spatial acceleration to isolate the effect of region partitioning.
Tab.~\ref{tab:threshold} reveals a consistent trade-off between fidelity and efficiency.
As $\tau$ increases from $0.70$ to $0.90$, fidelity to the unaccelerated outputs improves monotonically, with PSNR rising from $30.75$ to $32.48$, SSIM from $0.935$ to $0.955$, and LPIPS falling from $0.066$ to $0.042$.
However, processing more tokens per model evaluation reduces the speedup from $1.95\times$ to $1.61\times$.
Near the default, for $\tau\in\{0.78,0.82,0.86\}$, PSNR varies from $31.55$ to $32.04$ and LPIPS from $0.045$ to $0.051$, which indicates modest sensitivity.
These results support $\tau=0.82$ as a balanced choice, which we use for all models and benchmarks in Tabs.~\ref{tab:quantitative_comparison} and~\ref{tab:quantitative_comparison_gie} without retuning.

\section{Ablation of the extrapolation strength}
\label{app:gamma}

\begin{table}[t]
    \centering
    \caption{\textbf{Ablation of the extrapolation strength $\gamma$.} Results are obtained on a 330-sample subset of GEdit-Bench. The default setting is highlighted in green. Best and second-best results are shown in \textbf{bold} and \underline{underlined}, respectively.}
    \label{tab:gamma}
    \small
    \begin{tabular}{l|*{3}{C{1.2cm}}|C{1.2cm}}
        \toprule
        $\gamma$ & PSNR $\uparrow$ & SSIM $\uparrow$ & LPIPS $\downarrow$ & Spd. $\uparrow$ \\
        \midrule
        0.1 & 31.09 & 0.942 & 0.055 & 2.68$\times$ \\
        \rowcolor{lightgreen}
        0.5 & 31.66 & \textbf{0.945} & \textbf{0.052} & 2.68$\times$ \\
        1.0 & \textbf{31.71} & \underline{0.944} & \underline{0.054} & 2.68$\times$ \\
        1.5 & \underline{31.68} & 0.943 & 0.055 & 2.68$\times$ \\
        2.0 & 31.66 & 0.942 & 0.057 & 2.68$\times$ \\
        \bottomrule
    \end{tabular}
\end{table}

We ablate the extrapolation strength $\gamma$ in Eq.~\ref{eq:adaptive} on the same 330-sample subset of GEdit-Bench as Appendix~\ref{app:threshold}.
Since $\gamma$ only changes the weight of the extrapolation increment, all settings share the same $2.68\times$ speedup.
As $\alpha(t)=(1-t)^\gamma$, a smaller $\gamma$ assigns larger weights to extrapolation in early denoising steps, whereas a larger $\gamma$ attenuates extrapolation over a longer portion of the denoising trajectory.
As shown in Tab.~\ref{tab:gamma}, $\gamma=0.1$ yields the lowest PSNR of $31.09$, suggesting that strong extrapolation during early denoising interferes with structure formation.
Increasing $\gamma$ to $0.5$ raises PSNR to $31.66$ and yields the best SSIM ($0.945$) and LPIPS ($0.052$).
Further increasing $\gamma$ keeps PSNR within $31.66$--$31.71$ but gradually worsens SSIM to $0.942$ and LPIPS to $0.057$ at $\gamma=2.0$, suggesting that excessive attenuation limits the contribution of extrapolation to detail refinement.
We therefore set $\gamma=0.5$ by default.

\begin{table}[t]
    \centering
    \caption{\textbf{Comparison between constant and time-dependent extrapolation weights.} Results are obtained on a 330-sample subset of GEdit-Bench. The default setting is highlighted in green. Best and second-best results are shown in \textbf{bold} and \underline{underlined}, respectively.}
    \label{tab:constant_alpha}
    \small
    \setlength{\tabcolsep}{4pt}
    \begin{tabular}{l|*{6}{C{1.1cm}}|C{1.1cm}}
        \toprule
        $\alpha(t)$ & SC $\uparrow$ & PQ $\uparrow$ & DF $\downarrow$ & PSNR $\uparrow$ & SSIM $\uparrow$ & LPIPS $\downarrow$ & Spd. $\uparrow$ \\
        \midrule
        $0.00$ & 8.203 & \underline{7.967} & 0.072 & 31.57 & 0.939 & 0.061 & 2.68$\times$ \\
        $0.25$ & 8.206 & 7.955 & 0.059 & \underline{31.61} & 0.942 & 0.056 & 2.68$\times$ \\
        $0.50$ & \underline{8.233} & 7.942 & 0.048 & 31.48 & \underline{0.943} & \underline{0.055} & 2.68$\times$ \\
        $0.75$ & 8.182 & 7.927 & \textbf{0.041} & 31.18 & 0.942 & \underline{0.055} & 2.68$\times$ \\
        $1.00$ & 8.206 & \underline{7.967} & \textbf{0.041} & 30.72 & 0.939 & 0.058 & 2.68$\times$ \\
        \rowcolor{lightgreen}
        $(1-t)^{0.5}$ & \textbf{8.245} & \textbf{7.979} & \underline{0.042} & \textbf{31.66} & \textbf{0.945} & \textbf{0.052} & 2.68$\times$ \\
        \bottomrule
    \end{tabular}
\end{table}

To examine whether the time-dependent weight is preferable to a tuned constant weight, we compare it with constant weights $\alpha(t)\equiv\alpha$ at the same speedup in Tab.~\ref{tab:constant_alpha}.
Constant weights trade detail fidelity against similarity to the unaccelerated results: increasing $\alpha$ from $0$ to $1$ reduces DF from $0.072$ to $0.041$ but lowers PSNR from $31.57$ to $30.72$.
By attenuating extrapolation during structure formation and strengthening it during detail refinement, the time-dependent weight mitigates this trade-off and achieves the best scores on five of the six metrics.
Notably, its average value over the skipped timesteps is approximately $0.55$, yet it outperforms the constant weight $\alpha=0.5$ on all six metrics.
The improvement therefore stems from how the weight varies across timesteps rather than from its average magnitude.

\section{Ablation of the extrapolation order}
\label{app:order}

\begin{table}[t]
    \centering
    \caption{\textbf{Ablation of extrapolation order.} Order 0 corresponds to velocity reuse, and order 1 is our default. Best and second-best results among accelerated variants are shown in \textbf{bold} and \underline{underlined}, respectively.}
    \label{tab:order}
    \small
    \setlength{\tabcolsep}{2pt}
    \begin{tabular}{l|*{6}{C{1.2cm}}|*{2}{C{1.2cm}}}
        \toprule
        \multirow{2}{*}{\textbf{Method}} & \multicolumn{6}{c|}{\textbf{Editing Quality}} & \multicolumn{2}{c}{\textbf{Editing Efficiency}} \\
        \cmidrule(lr){2-7} \cmidrule(lr){8-9}
         & SC $\uparrow$ & PQ $\uparrow$ & DF $\downarrow$ & PSNR $\uparrow$ & SSIM $\uparrow$ & LPIPS $\downarrow$ & Lat. $\downarrow$ & Spd. $\uparrow$ \\
        \midrule
        \rowcolor{lightgray}
        Step1X-Edit & 8.287 & 8.107 & 0.000 & -- & -- & -- & 79.11 & 1.00$\times$ \\
        Order 0  & \underline{8.218} & \underline{8.036} & 0.073 & \underline{31.71} & 0.941 & 0.057 & 29.47 & 2.68$\times$ \\
        \rowcolor{lightgreen}
        Order 1  & \textbf{8.238} & \textbf{8.050} & \textbf{0.046} & \textbf{31.79} & \textbf{0.947} & \textbf{0.049} & 29.47 & 2.68$\times$ \\
        Order 2  & 8.190 & 8.020 & \underline{0.048} & 31.26 & \underline{0.944} & \underline{0.054} & 29.47 & 2.68$\times$ \\
        Order 3  & 7.748 & 7.361 & 0.090 & 27.67 & 0.905 & 0.099 & 29.47 & 2.68$\times$ \\
        \bottomrule
    \end{tabular}
\end{table}

\begin{figure}[t]
    \centering
    \includegraphics[width=0.7\linewidth]{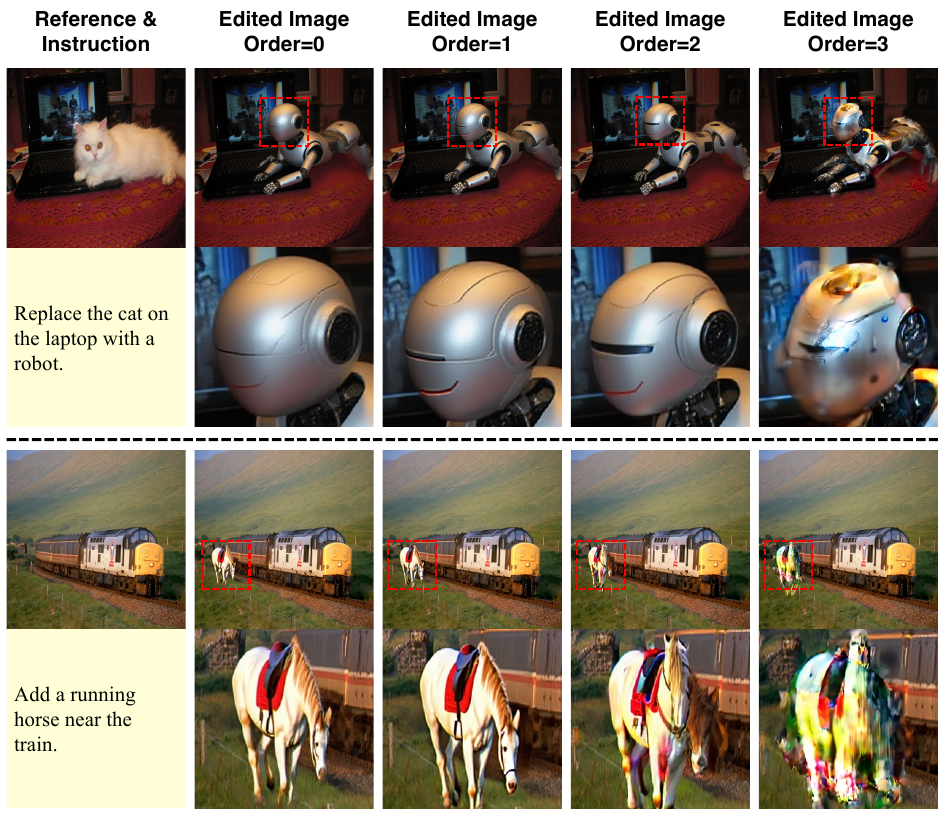}
    \caption{\textbf{Effect of extrapolation order on editing results.} First-order extrapolation recovers finer details than velocity reuse (order 0). Second-order extrapolation sharpens some features but introduces color artifacts, while third-order extrapolation produces severe color and structural distortions.}
    \label{fig:order}
\end{figure}

\ours{} constructs its default first-order extrapolation increment from the two most recent evaluated velocities (Eq.~\ref{eq:velocity_increment}).
To examine the effect of extrapolation order, we interpolate the velocities from the $k+1$ most recent evaluations with a polynomial of degree at most $k$.
Let $t^{(j)}$ denote the timestep of the $j$-th most recent evaluation.
At a skipped timestep $t$, the extrapolated velocity is given by the Lagrange form:
\begin{equation}
    \hat{\mathbf{v}}^{(k)}(t)
    = \sum_{j=1}^{k+1} w_j(t)\,\mathbf{v}_\theta(t^{(j)}),
    \quad
    w_j(t)
    = \prod_{\substack{m=1 \\ m\neq j}}^{k+1}
    \frac{t-t^{(m)}}{t^{(j)}-t^{(m)}}.
    \label{eq:lagrange}
\end{equation}
We replace the increment in Eq.~\ref{eq:velocity_extrapolation} with $\mathbf{v}_\delta^{(k)}(t)=\hat{\mathbf{v}}^{(k)}(t)-\mathbf{v}_\theta(t^{(1)})$, retaining the adaptive weight $\alpha(t)$ and applying extrapolation only within the edit region.
Here, $k=0$ yields $\mathbf{v}_\delta^{(0)}(t)=\mathbf{0}$ and thus velocity reuse, while $k=1$ recovers our default increment.
We compare $k\in\{0,1,2,3\}$ using Step1X-Edit on GEdit-Bench under the experimental settings in Sec.~\ref{sec:experiments}.

Tab.~\ref{tab:order} and Fig.~\ref{fig:order} show that first-order extrapolation improves editing quality over velocity reuse, whereas increasing the order further degrades quality.
Velocity reuse produces overly smooth details on the robot and the horse, with DF and LPIPS of $0.073$ and $0.057$, respectively.
First-order extrapolation recovers finer details, reducing DF to $0.046$ and LPIPS to $0.049$ while improving SC, PQ, PSNR, and SSIM.
Second-order extrapolation sharpens some features on the robot's head but introduces unnatural magenta patches on the horse.
Its DF ($0.048$) remains close to that of first order, yet SC, PQ, and PSNR fall to $8.190$, $8.020$, and $31.26$, respectively, all below those of velocity reuse.
Third-order extrapolation produces severe color and structural distortions, accompanied by further declines in SC and PQ to $7.748$ and $7.361$, an increase in DF to $0.090$, and a decrease in PSNR to $27.67$.
With all tested orders achieving the same reported $2.68\times$ speedup, first-order extrapolation provides the best scores on all six quality metrics, supporting our default choice.

\section{Mask visualization}
\label{app:mask}

\begin{figure}[t]
    \centering
    \includegraphics[width=\linewidth]{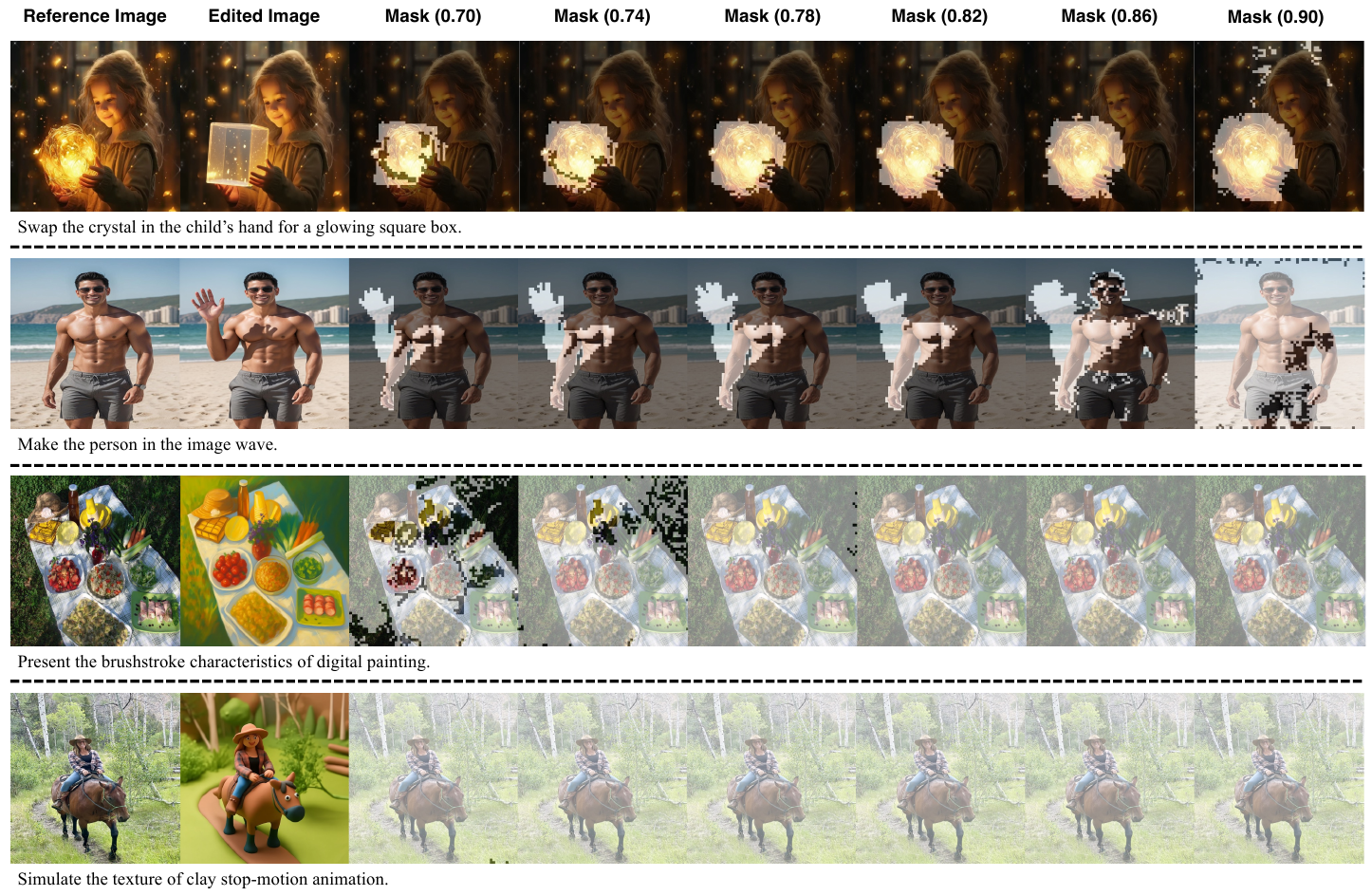}
    \caption{\textbf{Region partitioning masks at different thresholds $\tau$.} Rows 1--2 show local edits, and rows 3--4 show global edits. Highlighted and darkened tokens denote edit and non-edit tokens, respectively.}
    \label{fig:ablation_mask}
\end{figure}

Fig.~\ref{fig:ablation_mask} complements the quantitative ablation in Appendix~\ref{app:threshold} by visualizing the effect of $\tau$ on mask coverage for local and global edits.
For local edits (rows 1--2), low thresholds ($\tau\leq0.74$) identify the core target regions but leave gaps, including parts of the glowing crystal in row 1 and the torso in row 2.
Increasing $\tau$ to $0.78$--$0.82$ produces more complete coverage: the masks in row 1 encompass the crystal and the extent of the replacement box, while the masks in row 2 cover both the original and raised arm positions.
Higher thresholds also include instruction-irrelevant content, with scattered background tokens appearing at $\tau=0.86$ in row 2 and coverage extending beyond the target regions in both examples at $\tau=0.90$, which reduces the savings from spatial acceleration.
For global edits (rows 3--4), the masks cover nearly the entire image from $\tau=0.78$ onward in row 3 and at all tested thresholds in row 4.
Lower thresholds leave scattered gaps in row 3, excluding parts of the scene that require modification.
Together with the quantitative results in Tab.~\ref{tab:threshold}, these examples support the default $\tau=0.82$, which covers the target content in both local and global edits while excluding instruction-irrelevant regions from computation.

\section[Localization accuracy of region partitioning]{Localization accuracy of region partitioning}
\label{app:localization}

\begin{table}[t]
    \centering
    \caption{\textbf{Localization accuracy of region partitioning.} Masks are compared with pseudo ground-truth masks (Appendix~\ref{app:detail_fidelity}) on local edits from the 330-sample subset of GEdit-Bench. IoU is reported over all samples and separately for small ($<10\%$), medium ($10$--$30\%$), and large ($>30\%$) edit regions.}
    \label{tab:localization}
    \small
    \setlength{\tabcolsep}{4pt}
    \begin{tabular}{l|cc|cccc}
        \toprule
        \multirow{2}{*}{\textbf{Region Part.}} & \multirow{2}{*}{Recall $\uparrow$} & \multirow{2}{*}{Precision $\uparrow$} & \multicolumn{4}{c}{IoU $\uparrow$} \\
        \cmidrule(lr){4-7}
         & & & All & Small & Medium & Large \\
        \midrule
        RegionE & \textbf{0.719} & 0.671 & 0.459 & 0.500 & 0.461 & 0.440 \\
        \ours{} & 0.684 & \textbf{0.773} & \textbf{0.493} & \textbf{0.607} & \textbf{0.494} & \textbf{0.442} \\
        \bottomrule
    \end{tabular}
\end{table}

To assess the reliability of region partitioning, we compare the masks of \ours{} and RegionE with the pseudo ground-truth masks (Tab.~\ref{tab:localization}).
Compared with RegionE, \ours{} achieves higher precision ($0.773$ versus $0.671$) at a slightly lower recall, indicating that its edit regions contain fewer tokens outside the edited content.
\ours{} also improves IoU from $0.459$ to $0.493$, with the largest gain for small edits.
We further examine samples whose masks deviate from the pseudo masks and find two main causes.
First, the pseudo mask can be larger than the edited content, which lowers recall.
For instance, when only one word on a menu is replaced, the pseudo mask covers the entire menu, whereas \ours{} marks only the replaced word.
Second, the editing model can alter the entire image in response to a local instruction, which lowers precision.
For instance, when the model changes the material of an object and also modifies its surroundings, \ours{} correctly marks these changed regions, whereas the pseudo mask covers only the target object.
These deviations thus mainly reflect inaccurate pseudo masks or over-editing by the model rather than errors in region partitioning.

\begin{table}[t]
    \centering
    \caption{\textbf{Human evaluation on Step1X-Edit.} Each entry represents the mean rating (1--5) over 24 annotators and 66 samples from GEdit-Bench.}
    \label{tab:human_study}
    \small
    \setlength{\tabcolsep}{6pt}
    \begin{tabular}{l|*{3}{C{2cm}}}
        \toprule
        \textbf{Method} & Detail $\uparrow$ & Preservation $\uparrow$ & Quality $\uparrow$ \\
        \midrule
        TaylorSeer & 3.682 & 3.521 & 3.240 \\
        TeaCache & 3.672 & 3.639 & 3.326 \\
        RAS & 3.232 & 3.593 & 3.003 \\
        SpotEdit & 3.457 & 3.604 & 3.124 \\
        RegionE & \underline{3.819} & \underline{3.665} & \underline{3.368} \\
        \rowcolor{lightgreen}
        \ours{} (Ours) & \textbf{3.881} & \textbf{3.698} & \textbf{3.386} \\
        \bottomrule
    \end{tabular}
\end{table}

\section[Human evaluation]{Human evaluation}
\label{app:human_study}

The automated metrics in Sec.~\ref{sec:experiments} either quantify agreement with the unaccelerated outputs (DF, PSNR, SSIM, and LPIPS) or rely on a single VLM evaluator (SC and PQ).
To complement these metrics, we conduct a human evaluation on Step1X-Edit using 66 samples from GEdit-Bench, with 6 samples from each of the 11 editing tasks.
For each sample, 24 annotators view the reference image, the editing instruction, and the anonymized outputs of the six acceleration methods.
The outputs are presented in random order.
The annotators rate each output on a five-point scale for three criteria: fine detail within the edit region (Detail), preservation of the non-edit region (Preservation), and overall editing quality (Quality).
As shown in Tab.~\ref{tab:human_study}, \ours{} receives the highest mean rating on all three criteria, followed by RegionE.
Since these ratings rely on neither the unaccelerated outputs nor a VLM evaluator, they provide independent evidence for the improvements of \ours{} in fine detail and non-edit preservation.

\section{Limitations and future work}
\label{app:limitations}

\ours{} focuses on how to approximate velocities at skipped timesteps, while its default evaluation schedule remains fixed: it retains the full-image evaluations of RegionE~\citep{chen2025regione} and evaluates the edit region at predetermined steps (Sec.~\ref{sec:experiments}).
In addition, the extrapolation weight $\alpha(t)$ depends only on the timestep, with $\gamma$ shared across models, and thus does not adapt to the velocity variation of individual samples or tokens.
Moreover, the savings from spatial acceleration depend on the extent of the edit region: For global edits, the edit region covers nearly the entire image, leaving few noisy image tokens that can be excluded from model evaluations.

Future work could use velocity variation to jointly adapt the evaluation schedule and extrapolation strength.
Large extrapolation increments could indicate when a model evaluation is needed, while sample- or token-specific velocity variation could guide the weight $\alpha(t)$.
Extending \ours{} to video editing is another promising direction: edits localized in space and time could enable selective computation across both image regions and video frames.

\end{document}